\documentclass[twoside,11pt]{article}

\usepackage{comment}
\usepackage{float}
\usepackage{amsmath}
\usepackage{algorithm}
\usepackage{algorithmic}
\usepackage{subcaption}
\usepackage{multirow}
\usepackage{booktabs}
\usepackage{tabularx}
\usepackage{microtype}
\usepackage{placeins}
\usepackage{jmlr2e}
\newcommand{\ie}{i.e.,}

\usepackage{lastpage}

\ShortHeadings{Multiplicative Iterative Algorithm for Policy Optimization}{P and Stoica and Arora and Babu}
\firstpageno{1}

\begin{document}

\title{Multiplicative Policy Optimization Algorithm for Reinforcement Learning}

\author{\name Gurucharan P \email crz258606@iitd.ac.in \\
       \addr Centre for Applied Research in Electronics\\
       Indian Institute of Technology Delhi\\
       Hauz Khas, New Delhi 110016, India
       \AND
       \name Petre Stoica \email ps@it.uu.se \\
       \addr Department of Information Technology\\
        Division of Systems and Control\\
        Uppsala University, Uppsala, Sweden
        \AND
       \name Aakash Arora \email aarora@iitd.ac.in \\
       \addr Centre for Applied Research in Electronics\\
       Indian Institute of Technology Delhi\\
       Hauz Khas, New Delhi 110016, India
        \AND
       \name Prabhu Babu \email prabhubabu@iitd.ac.in \\
       \addr Centre for Applied Research in Electronics\\
       Indian Institute of Technology Delhi\\
       Hauz Khas, New Delhi 110016, India}

\editor{My editor}

\maketitle

\begin{abstract}
Stable policy improvement is a central challenge in policy-based reinforcement learning. Trust Region Policy Optimization (TRPO) obtains a policy-improvement bound by replacing the candidate-policy state-visitation distribution in the performance-difference formula with the current-policy distribution, and controlling the resulting approximation through a Kullback-Leibler (KL) trust region. Proximal Policy Optimization (PPO) replaces the constrained update with a clipped first-order surrogate. This paper revisits policy improvement using the exact performance-difference identity. We first derive a tighter majorizing surrogate for the performance cost function. Minimizing this surrogate yields a closed-form multiplicative update where the scaling depends on the discount factor. Although this is an exact majorization-minimization (MM) step for the derived surrogate, the scaling makes the update rather conservative when the discount factor is close to one. We therefore introduce MIAPO (Multiplicative Iterative Algorithm for Policy Optimization), an MM-inspired update by modifying the scaling factor. The resulting update possesses the desirable property of monotonically decreasing the cost function. For a finite discounted Markov Decision Process (MDP) with a full-support initial-state distribution, we prove that non-negativity of the advantage function for all state–action pairs is both necessary and sufficient for global optimality, and we show that every accumulation point of the MIAPO iterates satisfies this optimality condition and achieves the global optimum in the policy space. We compare MIAPO with the classic PPO and the more recent Simple Policy Optimization (SPO) in several numerical experiments and show that MIAPO achieves faster convergence and zero optimality gap in model-based finite MDPs while remaining competitive in continuous-control and visual tasks such as MuJoCo and Atari.
\end{abstract}


\section{Introduction}

Reinforcement learning (RL) is a framework for sequential decision-making in which an agent learns an optimal behavior through interactions with the environment. With the integration of deep neural networks, deep reinforcement learning (DRL) has enabled learning effective policies in high-dimensional and complex environments~\citep{mnih2015human,mnih2016asynchronous}. DRL has demonstrated success in various domains, including game playing~\citep{mnih2015human,silver2017mastering}, robotic control~\citep{lee2020learning,radosavovic2024real}, and large-scale multi-agent systems~\citep{ye2020mastering}. More recently, RL has also been successfully applied to aligning large language models with human preferences~\citep{ouyang2022training}.

Policy-based reinforcement learning optimizes a stochastic policy to minimize expected cumulative cost (or, equivalently, to maximize expected cumulative reward). A central difficulty is that a policy update changes not only the action distribution at a given state but also the distribution of the states visited in the future. Consequently, a surrogate objective in which terms depending on the future policy are evaluated using data collected under the current policy need not accurately represent the performance of a substantially changed policy. This issue is particularly important in deep reinforcement learning, where policy updates are estimated from finite batches of trajectories.

The performance-difference identity gives an exact starting point for analyzing this issue. For a current policy $\pi$ and a candidate policy $\widetilde{\pi}$, it expresses the difference in their expected discounted costs using the advantage of $\pi$, averaged over the state-visitation distribution induced by $\widetilde{\pi}$. The candidate-policy occupancy is the source of the difficulty: it depends on the very policy being optimized.

Among the different approaches to RL, policy gradient methods provide a direct means of optimizing parameterized stochastic policies by estimating gradients of the expected performance objective~\citep{williams1992simple,sutton2000policy,peters2008reinforcement,sutton2018reinforcement}. Building on this framework, algorithms such as trust region policy optimization (TRPO)~\citep{schulman2015trpo} and proximal policy optimization (PPO)~\citep{schulman2017ppo} have been developed to improve the stability and reliability of policy updates. 

TRPO, built on the policy-improvement framework of ~\citet{kakade2002approximately}, replaces the candidate-policy state-visitation distribution in the exact identity with the current-policy distribution. It then bounds the discrepancy between the resulting surrogate and the true performance using total-variation and KL-divergence arguments, and constrains the policy change through a trust-region condition. This provides a principled policy-improvement mechanism, but its practical implementation involves solving a constrained second-order optimization problem, typically using conjugate-gradient iterations. Importantly, the replacement of the candidate occupancy by the current occupancy is an approximation step in the construction of the TRPO surrogate.

Proximal Policy Optimization (PPO)~\citep{schulman2017ppo} made policy optimization simpler by using a clipped probability-ratio objective and standard first-order stochastic gradient descent (SGD). It supports repeated minibatch epochs and is computationally convenient. The clipping operation, however, is a modification of the surrogate objective; it is not obtained by directly majorizing the exact performance function. PPO's practical success motivates the search for first-order updates whose structure can be traced more directly to the policy-improvement relation.

Our approach takes the exact performance-difference formula as its starting point and retains the candidate-policy state-visitation distribution during the derivation. We shift the advantage by a uniform upper bound so that the resulting coefficients are non-positive. This sign property allows us to apply the scalar inequality $x\geq 1+\log x$ to the ratio of candidate and current state-action occupancies. The resulting bound contains a logarithmic policy-ratio term and a KL divergence between the state-visitation distributions. We then bound this state-visitation KL divergence by an expected policy KL divergence. These steps yield a majorizer that is tight at the current policy.

The exact minimizer of this majorizer consists of multiplicative policy update of the form
\[
\widetilde{\pi}^{\textrm{MM}}(a\mid s)
=\pi(a\mid s)\left(1-\frac{1-\gamma}{\epsilon_{\pi}}A_\pi(s,a)\right).
\]
where $\epsilon_{\pi}$ is a positive scalar that depends on $\pi$ and $\gamma$ is the discount factor. However, because $1-\gamma$ is small in many discounted control problems, the resulting probability ratios are confined to a narrow interval around one. The MM update can therefore be very conservative.

We use this observation to motivate an update in which the factor $(1-\gamma)$ is omitted:
\[
\widetilde{\pi}^{\textrm{MIAPO}}(a\mid s)
=\pi(a\mid s)\left(1-\frac{A_\pi(s,a)}{\epsilon_{\pi}}\right),
\]
 We call this update \textbf{MIAPO} (Multiplicative Iterative Algorithm for Policy Optimization) and describe it as MM-inspired: the MM derivation motivates its multiplicative structure, while its descent property is established directly from the exact performance-difference identity. It is worth noting that the MIAPO iteration, unlike many other methods for policy optimization (such as TRPO and PPO), does not require the choice of any hyperparameters; and the same is true for the corresponding objective criterion, presented later in (\ref{eq:miapo_actor_fit}), which is to be used for parametrized policies. 

For a finite discounted MDP with a full-support initial-state distribution, a policy $\pi^*$ is globally cost-optimal if and only if $A_{\pi^*}(s,a) \ge 0$ for all $(s,a) \in \mathcal{S} \times \mathcal{A}$. We provide two complementary proofs of this necessary-and-sufficient condition in the appendix: a direct value-function argument and an independent Lagrangian based argument, which also yields the relation $\pi^*(a\mid s)A_{\pi^*}(s,a) = 0$. Furthermore, starting from a strictly positive interior policy $\pi_0(a \mid s) > 0$, we show that an accumulation point $\bar{\pi}$ of the MIAPO algorithm satisfies $A_{\bar{\pi}}(s,a) \ge 0$ for all $(s,a)$, thereby achieving global optimality in the exact policy space.

The main contributions of our work are as follows:
\begin{itemize}
    \item We derive a tight-at-the-current-policy majorizing bound starting from the exact performance-difference identity, without first replacing the candidate-policy state-visitation distribution by the current-policy distribution, and show that this MM surrogate is tighter than the TRPO surrogate whenever $\gamma \ge 2/3$.
    \item We characterize the exact MM minimizer and identify the $(1-\gamma)$ factor as the source of its conservative probability-ratio range.
   \item We introduce MIAPO, an MM-inspired multiplicative policy update, and prove its simplex invariance, strict interior positivity, and expected monotonic cost descent. We further derive the necessary and sufficient conditions for global optimality under full initial-state support and prove that every accumulation point of the MIAPO iterates in finite discounted MDPs attains the global optimum.
   \item We discuss how the MIAPO policy-space update can be distilled to the parameterized policies and discuss the finite-sample implementations.
\end{itemize}

The remainder of the paper is organized as follows. Section~\ref{sec:background} reviews the MDP setting, TRPO, PPO, and the MM framework. Section~\ref{sec:methodology} derives the majorizer, introduces MIAPO and proves the global optimality of MIAPO iterates. Section~\ref{sec:parameterized} discusses the parameterized policy implementation. The experimental section compares MIAPO with the classic PPO and the more recent SPO ~\citep{xie2025simple} for model-based finite MDPs, classic control, MuJoCo continuous-control tasks, and Atari environments, analyzing convergence speed, optimality gaps and final returns.

\section{Background}\label{sec:background}
In this section, we introduce the fundamental concepts and notation used throughout the paper. We begin with the basic definitions of policy optimization in the discounted Markov decision process (MDP) setting. We then review two widely used policy optimization methods, Trust Region Policy Optimization (TRPO) and Proximal Policy Optimization (PPO), highlighting the key ideas underlying their respective update mechanisms.
\subsection{Policy Optimization: Basic Definitions}

Consider an infinite-horizon discounted MDP, defined by the tuple $(\mathcal{S},\mathcal{A},P,c,\rho_0,\gamma),$ where $\mathcal{S}$ is a finite state space, $\mathcal{A}$ is a finite action space, 
$P:\mathcal{S}\times\mathcal{A}\times\mathcal{S}\rightarrow[0,1]$ denotes the transition probability distribution, $c:\mathcal{S}\rightarrow\mathbb{R}$ is the cost function, $\rho_0:\mathcal{S}\rightarrow[0,1]$ is the distribution of the initial state $s_0$, and $\gamma\in(0,1)$ is the discount factor.
Let $\pi$ denote a stochastic policy, where $\pi(a\mid s)$ is the probability of selecting action $a\in\mathcal{A}$ in state $s\in\mathcal{S}$. The expected discounted cost under policy $\pi$ is defined as
\begin{equation}
\eta(\pi)
=
\mathbb{E}_{s_0,a_0,s_1,\ldots}
\left[
\sum_{t=0}^{\infty}\gamma^t c(s_t)
\right],
\end{equation}
\[
s_0\sim\rho_0,\qquad
a_t\sim\pi(\cdot\mid s_t),\qquad
s_{t+1}\sim P(\cdot\mid s_t,a_t).
\]

We use the standard definitions of the state-action value function $Q_\pi$, the value function $V_\pi$, and the advantage\footnote{By a slight abuse of language we will call $A_{\pi}$ the advantage function despite the fact that when it is defined in terms of the cost it should be more appropriately called the disadvantage function.} function $A_\pi$:
\begin{align}
Q_\pi(s_t,a_t)
&=
\mathbb{E}_{s_{t+1},a_{t+1},\ldots}
\left[
\sum_{l=0}^{\infty}\gamma^l c(s_{t+l})
\right], \nonumber \\
V_\pi(s_t)
&=
\mathbb{E}_{a_t,s_{t+1},\ldots}
\left[
\sum_{l=0}^{\infty}\gamma^l c(s_{t+l})
\right],\\
A_\pi(s_t,a_t)
&=
Q_\pi(s_t,a_t)-V_\pi(s_t), \nonumber
\end{align}
\[
a_t\sim\pi(\cdot\mid s_t),\qquad
s_{t+1}\sim P(\cdot\mid s_t,a_t).
\]

A useful identity relating the expected discounted costs of two policies
$\pi$ and $\tilde{\pi}$ is given by the performance-difference relation (see \citep{kakade2002approximately})
(we provide a self contained proof of this identity using the notations of this paper in Appendix \ref{app:proof}):
\begin{equation}
\eta(\tilde{\pi})
=
\eta(\pi)
+
\mathbb{E}_{s_0,a_0,\dots}
\left[
\sum_{t=0}^{\infty}
\gamma^t A_\pi(s_t,a_t)
\right].
\label{eq:og_performance_difference}
\end{equation}

To express this relation in terms of state visitation frequencies, define the
unnormalized discounted state-visitation frequency under policy $\pi$ as
\begin{align}
\label{visit}
\rho_\pi(s)
=
\sum_{t=0}^{\infty}
\gamma^t
\Pr\nolimits_{\pi}(s_t=s),
\end{align}
where $s_0\sim\rho_0$ and subsequent states and actions are generated according to policy $\pi$. Observe that
 \begin{align}
 \sum_s \rho_{\tilde{\pi}}(s)
 :=
 \sum_{s}\sum_{t=0}^{\infty}\gamma^t \textrm{Pr}_{\tilde{\pi}}(s_t=s)
 &=
 \frac{1}{1-\gamma}
  \label{eq:unnormalized_visitation1}
 \end{align}
 and let 
 \begin{align}
  d_{\pi}(s): = (1-\gamma) \rho_{\pi}(s).
 \label{eq:unnormalized_visitation2}
 \end{align}
Rearranging (\ref{eq:og_performance_difference}) to sum over states instead of timesteps, we obtain (see Appendix \ref{app:proof}):
\begin{equation}
\eta(\tilde{\pi}) 
= 
\eta(\pi) 
+
\sum_s 
\rho_{\tilde{\pi}}(s) 
\sum_a 
\tilde{\pi}(a\mid s)A_{\pi}(s,a).
\label{eq:performance_difference} 
\end{equation} 
Finally we state the policy optimization problem that is the central theme of this paper:
\begin{eqnarray}
\min_{\widetilde{\pi} \in \Delta} & \;\eta(\widetilde{\pi})
\label{eq:RLP}
\end{eqnarray}
where $ \Delta := \left\{ \tilde{\pi}(a \mid s) \;\middle|\; \sum_{a} \tilde{\pi}(a \mid s) = 1 \text{ and } \tilde{\pi}(a \mid s) \ge 0 \;\forall  \; (s,a) \right\}$ is the probability simplex.

\subsection{TRPO}
The performance difference between a candidate policy $\tilde{\pi}$ and the current policy $\pi$ can be expressed exactly using (\ref{eq:performance_difference}). Since $\rho_{\tilde{\pi}}(s)$ depends on the candidate policy, \citet{schulman2015trpo} noted that directly minimizing (\ref{eq:performance_difference}) would be difficult, thus in TRPO they replaced $\rho_{\tilde{\pi}}$ with the current-policy distribution $\rho_{\pi}$ to obtain the following surrogate: 
\begin{equation} L_{\pi}(\tilde{\pi}) = \eta(\pi) + \sum_{s,a} \rho_{\pi}(s) \tilde{\pi}(a\mid s)A_{\pi}(s,a), \label{eq:trpo_surrogate} \end{equation} 
with
\begin{equation} 
L_{\pi}(\pi) = \eta(\pi) 
\end{equation} 
However $L_{\pi}(\widetilde{\pi})$ does not globally upperbound $\eta(\widetilde{\pi})$ for any $\widetilde{\pi} \neq \pi$ and therefore mininizing (\ref{eq:trpo_surrogate}) can lead to poor policies. Thus \citet{schulman2015trpo} penalized $L_{\pi}(\widetilde{\pi})$ with a Kullback-Leibler (KL) divergence penalty such that the penalized criterion globally upperbounds $\eta(\widetilde{\pi})$:
\begin{equation} 
\begin{aligned}
g_{\pi}^{\textrm{TRPO}}(\tilde{\pi}) &= \eta(\pi) + \sum_{s,a} \rho_{\pi}(s) \pi(a\mid s) A_{\pi}(s,a) \frac{\tilde{\pi}(a\mid s)}{\pi(a\mid s)} + \frac{2 \epsilon_{\pi} \gamma}{1-\gamma} \sum_s \rho_{\pi}(s) D_{\rm KL}\!\left(\pi(\cdot\mid s)\,
\middle\|\,\widetilde{\pi}(\cdot\mid s)\right)\\ &\geq \eta(\widetilde{\pi})
\label{eq:trpo_bound} 
\end{aligned}
\end{equation} 
where 
\begin{equation}
    \epsilon_{\pi} := \max_{a,s} |A_{\pi}(s,a)|. \label{eq:eps}
\end{equation}

\citet{schulman2015trpo} noted that the minimizer of (\ref{eq:trpo_bound}) yields a very conservative update $\widetilde{\pi}$, and hence suggested solving instead the following constrained trust region minimization problem:
\begin{eqnarray}
\min_{\widetilde{\pi} \in \Delta} &\; \sum_{s,a} \rho_{\pi}(s) \pi(a\mid s) A_{\pi}(s,a) \frac{\tilde{\pi}(a\mid s)}{\pi(a\mid s)} \nonumber \\
\textrm{subject to} & \; \sum_s \rho_{\pi}(s) D_{\rm KL}\!\left(\pi(\cdot\mid s)\,
\middle\|\,\widetilde{\pi}(\cdot\mid s)\right) \leq \delta
\label{trpo_min}
\end{eqnarray}
where $\delta$ is typically chosen to be $0.01$. Although solving (\ref{trpo_min}) provides a principled mechanism for restricting policy changes and establishes a connection between the surrogate and policy improvement, its practical implementation requires using a constrained second-order procedure based on conjugate-gradient iterations. Thus, TRPO due to its computationally intensive nature is not applicable to problems with large state-action spaces, motivating a search for simpler first-order alternatives.

\subsection{PPO}
\label{sec: background_ppo}
PPO~\citep{schulman2017ppo} simplifies TRPO by optimizing a clipped probability-ratio surrogate using first-order methods. Let 
\begin{equation}
    r(\widetilde{\pi},\pi)
    :=\frac{\widetilde{\pi}(a\mid s)}
           {\pi(a\mid s)}.
    \label{eq:ppo_ratio}
\end{equation}
PPO minimizes the following clipped surrogate objective:
\begin{equation}
    g^{\mathrm{PPO}}_{\pi}(\widetilde{\pi})
    =\sum_{s,a} \rho_{\pi}(s) \pi(a \mid s)
    \min\left(
        r(\widetilde{\pi},\pi) A_{\pi}(s,a),
        \operatorname{clip}\big(r(\widetilde{\pi},\pi),
        1-\epsilon,1+\epsilon\big) A_{\pi}(s,a)
    \right).
    \label{eq:ppo_clip}
\end{equation}
where $\epsilon$ is usually chosen to be $0.2$, and
\begin{equation}
\operatorname{clip}(x, a, b) := \min\big(\max(x, a), b\big) = 
\begin{cases} 
a & \text{if } x < a, \\ 
x & \text{if } a \le x \le b, \\ 
b & \text{if } x > b.
\end{cases}
\end{equation}

The clipping operation removes the incentive to further increase or decrease the probability ratio once it moves beyond the prescribed range in a direction favored by the advantage, thereby limiting excessively large policy updates while retaining standard first-order optimization. Unlike TRPO, PPO optimizes the policy through multiple minibatch epochs using conventional SGD ~\citep{schulman2017ppo}. However, the clipping rule is introduced as a
modification of the surrogate used for optimization rather than being derived directly from the underlying policy-difference formula. Consequently, the clipped surrogate does not provide the same monotonic policy-improvement guarantee as the theoretically justified trust-region formulation underlying TRPO. This motivates  us to develop an alternative approach in which policy-update control is derived directly from the underlying policy-difference formula.

\subsection{Majorization Minimization (MM) Approach}
Before we embark on the presentation of our method we briefly introduce the majorization-minimization approach, which will be used in the derivation of our algorithm. 

The MM framework constructs a sequence of
tractable optimization problems whose solutions monotonically decrease the original
objective. Let $f(x)$ be the objective to be minimized over a feasible set
$\mathcal{X}$:
\begin{equation}
    \min_{x \in \mathcal{X}}\; f(x)
\end{equation}
At an iterate $x^{k}$, one constructs a surrogate
$g_{x^{k}}(x)$ satisfying the following two conditions
\begin{align}
g_{x^{k}}(x) &\geq f(x), \qquad x\in\mathcal{X},
\label{eq:mm_majorization}\\
g_{x^{k}}(x^{k}) &= f(x^{k}).
\label{eq:mm_tightness}
\end{align}
The first condition makes $g_{x^{k}}(\cdot)$ a global upper bound
(majorizer) of $f(x)$, and the second makes this bound tight at the current
iterate. The MM update minimizes the surrogate,
\begin{equation}
x^{k+1}\in\arg\min_{x\in\mathcal{X}}g_{x^{k}}(x).
\label{eq:mm_update_argmin}
\end{equation}
If this minimization is exact, then
\begin{equation}
f(x^{k+1})\leq g_{x^{k}}(x^{k+1})
\leq g_{x^{k}}(x^{k})=f(x^{k}),
\label{eq:mm_descent}
\end{equation}
so the original objective is non-increasing. The central idea is therefore not merely to approximate the objective, but to construct an upperbound that is both tractable and exact at the current iterate. Interested readers are referred to \citep{sun2017majorization} for more details on the surrogate construction and applications of MM to problems in several fields.

In the present policy-optimization setting, the objective involves the expected discounted cost of the candidate policy and depends on both this policy and its induced state-visitation distribution. Direct optimization of this cost function can therefore be difficult. Our approach
constructs an MM surrogate for $\eta(\widetilde{\pi})$ such that the surrogate is a global upper bound on the original objective and is exact at the current policy. The updated policy is then obtained by minimizing this
surrogate.

\section{MM and MIAPO}
\label{sec:methodology}

We first derive an MM upper bound for $\eta(\widetilde{\pi})$. We then minimize this bound to obtain an exact MM update and show that this bound is tigher than the TRPO bound in (\ref{eq:trpo_bound}). Finally, we introduce MIAPO by modifying the MM update, then prove MIAPO descent property and show its global convergence. 
\subsection{MM}

Consider the performance-difference identity in (\ref{eq:performance_difference}).

Let
\begin{equation}
w_\pi(s,a)=A_\pi(s,a)-\epsilon_\pi\leq0
\label{eq:epsilon_w_definition}
\end{equation}
where $\epsilon_{\pi}$ is as defined in (\ref{eq:eps}). Using $\sum_a\widetilde{\pi}(a\mid s)=1$ and
$\sum_s\rho_{\widetilde{\pi}}(s)=1/(1-\gamma)$, we can re-write (\ref{eq:performance_difference}) as:
\begin{equation}
\eta(\widetilde{\pi})
=\eta(\pi)+\frac{\epsilon_\pi}{1-\gamma}
+\sum_{s,a}\rho_{\tilde{\pi}}(s)
\widetilde{\pi}(a\mid s)w_\pi(s,a).
\label{eq:T_shifted}
\end{equation}

\begin{lemma} \label{lem:combined-upper-bound}
Assume that the current and candidate policies have positive action probabilities and that their discounted state-occupancy distributions are well-defined. Then
\begin{align}
\eta(\widetilde{\pi})
\leq{}g_{\pi}^{\textrm{MM}}({\widetilde{\pi}})
:={}& \eta(\pi) + \sum_{s,a}\rho_\pi(s)\pi(a\mid s)w_\pi(s,a)
\log\frac{\widetilde{\pi}(a\mid s)}{\pi(a\mid s)}
\nonumber\\
&+\frac{\gamma\epsilon_\pi}{1-\gamma}\sum_s\rho_\pi(s)
D_{\rm KL}\!\left(\pi(\cdot\mid s)\,
\middle\|\,\widetilde{\pi}(\cdot\mid s)\right).
\label{eq:exact_mm_surrogate}
\end{align}
and the bound is tight at
$\widetilde{\pi}=\pi$. 
\end{lemma}

\noindent\textit{Proof.} The proof combines the direct occupancy majorization with the state-visitation KL bound as shown in Appendix~\ref{app:direct-majorization}. 
\begin{lemma} \label{mm_trpo_comp}
The MM bound in (\ref{eq:exact_mm_surrogate}) is tighter than the TRPO bound in (\ref{eq:trpo_bound}) when $\gamma \geq 2/3$, \ie
\begin{equation}
    g_{\pi}^{\textrm{MM}}(\widetilde{\pi}) \leq g_{\pi}^{\textrm{TRPO}}(\widetilde{\pi}) 
\end{equation}
\end{lemma}
\begin{proof}
    See Appendix \ref{mm_trpo} for the proof.
\end{proof}

The surrogate in (\ref{eq:exact_mm_surrogate}) is separable in $s$, so its minimization reduces to a problem over the action-probability simplex. We derive the solution by forming the Lagrangian, imposing the normalization constraint, and verifying the resulting Karush–Kuhn–Tucker (KKT) conditions, see Appendix~\ref{app:exact-mm-minimize}. The minimizer is given by:
\begin{equation}
\widetilde{\pi}^{\rm MM}(a\mid s)
=\pi(a\mid s)\left(1-\frac{1-\gamma}{\epsilon_\pi}
A_\pi(s,a)\right).
\label{eq:exact_mm_update}
\end{equation}
This update satisfies the probability simplex constraint. By the definition of $\epsilon_{\pi}$, for every $(s, a)$ we have $A_{\pi}(s, a) \le \epsilon_{\pi}$, which implies:
\begin{equation*}
    1 - (1-\gamma) \frac{A_{\pi}(s, a)}{\epsilon_{\pi} } > 0 \implies \widetilde{\pi}^{\textrm{MM}}(a \mid s) > 0.
\end{equation*}
Furthermore, using the identity 
\begin{equation}
    \sum_{a \in \mathcal{A}} \pi(a \mid s) A_{\pi}(s, a) = 0, \label{eq:X} 
\end{equation}
which holds for every state $s$, and summing over $a \in \mathcal{A}$ in (\ref{eq:exact_mm_update}) we get:
\begin{equation*}
    \sum_{a} \widetilde{\pi}^{\textrm{MM}}(a \mid s) = \sum_{a} \pi(a \mid s) - \frac{1-\gamma}{\epsilon_{\pi}} \sum_{a} \pi(a \mid s) A_{\pi}(s, a) = 1. 
\end{equation*}

Although the update in (\ref{eq:exact_mm_update}) is obtained as a minimizer of the surrogate in (\ref{eq:exact_mm_surrogate}), which is tighter than the TRPO surrogate, the resulting update is also conservative. Specifically, for (\ref{eq:exact_mm_update})
\begin{equation}
\gamma\leq
\frac{\widetilde{\pi}^{\rm MM}(a\mid s)}{\pi(a\mid s)}
\leq 2-\gamma.
\label{eq:exact_mm_ratio_range}
\end{equation}
In particular, for $\gamma=0.99$ the probability ratio is restricted to the rather small interval $[0.99,1.01]$. 
\subsection{MIAPO}
As seen from (\ref{eq:exact_mm_ratio_range}), the presence of $(1-\gamma)$ in (\ref{eq:exact_mm_update}) makes the update conservative, so we omit that factor from (\ref{eq:exact_mm_update}) and define a new update (named MIAPO): 
\begin{equation}
\widetilde{\pi}^{\textrm{MIAPO}}(a\mid s)
=\pi(a\mid s)\left(1-\alpha\frac{A_\pi(s,a)}{\epsilon_{\pi}}\right).
\label{eq:miapo_update}
\end{equation}
Note that choosing $\alpha < 1$ makes it sure that the action with $A_{\pi}(s,a) = \epsilon_{\pi}$ is not eliminated from the updated policy. We will use $\alpha=0.99$ in all numerical experiments but included a generic $\alpha$ in (\ref{eq:miapo_update}) because later (in Theorem \ref{thm:1}) we will show that the iteration (\ref{eq:miapo_update}) monotonically decreases $\eta(\widetilde{\pi})$ for any $\alpha>0$. As $A_\pi(s,a)\leq\epsilon_\pi$, the update in (\ref{eq:miapo_update}) belongs to the probability simplex, see the discussion at the end of the previous subsection.

Following a calculation similar to (\ref{eq:exact_mm_ratio_range}) we get (for $\alpha = 0.99$):
\begin{equation}
0.01 \leq
\frac{\widetilde{\pi}^{\rm MIAPO}(a\mid s)}{\pi(a\mid s)}
\leq 1.99
\label{eq:exact_miapo_ratio_range}
\end{equation}
which is much less conservative than (\ref{eq:exact_mm_ratio_range}). 

The update in (\ref{eq:miapo_update}) is not an MM update but an MM-inspired one. Similar to the surrogate in (\ref{eq:exact_mm_surrogate}) that yields the minimizer in (\ref{eq:exact_mm_update}), minimizing the following function yields the update in (\ref{eq:miapo_update}):
\begin{align}
g_{\pi}^{\textrm{MIAPO}}({\widetilde{\pi}})
:={}&
\sum_{s,a}\rho_\pi(s)\pi(a\mid s)w_\pi(s,a)
\log\frac{\widetilde{\pi}(a\mid s)}{\pi(a\mid s)}.
\label{eq:miapo_surrogate}
\end{align}

Although the surrogate in (\ref{eq:miapo_surrogate}) is not a global upperbound for $\eta(\widetilde{\pi})$, the MIAPO update still inherits the desirable descent property: the expected discounted cost evaluated at the MIAPO iterates decreases at every iteration. We state this result
as Theorem \ref{thm:1} below and provide its proof in
Appendix~\ref{thm:miapo-monotonicity}.

The pseudocode in Algorithm \ref{alg:miapo-model-based} summarizes the steps of the proposed model-based multiplicative policy update algorithm.

\begin{algorithm}[!t]
\caption{MIAPO}
\label{alg:miapo-model-based}
\begin{algorithmic}[1]
\STATE \textbf{Input:}  $(\mathcal{S},\mathcal{A},P,\gamma)$
\STATE Initialize $\pi_0(a \mid s)=1/|\mathcal{A}|,\ \forall s,a$
\WHILE{not converged}
    \STATE Compute  $A_{\pi_k}(s,a) \; \forall \; (s,a)$
    \STATE Compute $\epsilon_{\pi_k}=\max_{s,a}|A_{\pi_k}(s,a)|$
    \STATE Compute $\pi_{k+1}(a \mid s)=\pi_k(a \mid s)\left(1- 0.99 \frac{A_{\pi_k}(s,a)}{\epsilon_{\pi_k}}\right)$
\ENDWHILE
\RETURN $\pi_{k+1}$
\end{algorithmic}
\end{algorithm}

\begin{theorem}
\label{thm:1}
Let $\pi_k$ and $\pi_{k+1}$ denote the $k$ and $k+1$ iterates of MIAPO. Then for a finite discounted MDP and for every initial state $s_0$, the MIAPO update (\ref{eq:miapo_update}) satisfies
\begin{equation}
\eta(\pi_{k+1})-\eta(\pi_k)
=-\frac{\alpha}{\epsilon_{\pi_k} }
\sum_{s,a}\rho_{\pi_{k+1}}(s)
\pi_{k}(a \mid s) (A_{\pi_k}(s,a))^2 \leq0.
\label{eq:miapo_descent}
\end{equation}
\end{theorem}
\begin{proof}
See Appendix \ref{thm:miapo-monotonicity} for the proof.
\end{proof}
Before we venture into studying the properties of the limit policy of the MIAPO iterates, we estabilish the necessary and sufficient conditions for the global minimum of (\ref{eq:RLP}).  
\begin{theorem}
\label{thm:advantage-optimality}
For a finite discounted MDP with a full support initial-state distribution ($\rho_0>0$), a policy $\pi^*$ is the global
optimizer of (\ref{eq:RLP}) if and only if
\begin{equation}
A_{\pi^*}(s,a)\geq0,\qquad \forall(s,a).
\label{eq:main_advantage_optimality}
\end{equation}
\end{theorem}
\begin{proof}
We provide two independent proofs of this theorem: Appendix~\ref{app:optimality-direct}
uses a direct value-function argument, while Appendix~\ref{app:optimality-lagrangian}
derives the same condition from the Lagrangian and KKT conditions.
\end{proof}

The above discussion has established that the update in (\ref{eq:miapo_update}) is less conservative than the MM update and, more importantly, that the MIAPO update also monotonically decreases the objective in (\ref{eq:RLP}). At the end of this section we address the convergence of MIAPO. It follows from Theorem \ref{thm:1} and the fact that $\eta(\widetilde{\pi})$ is bounded below by zero that the MIAPO iterates are convergent in the objective values. Furthermore, it is straightforward to verify that the conditions of Zangwill convergence theorem \citep{zangwill}, namely compactness and closedness of the MIAPO map, are satisfied and consequently the iterates $\{\pi_k\}$ converge to a limit policy. The next theorem proves that the limit policy of MIAPO is globally optimal. 

\begin{theorem}
Suppose $\pi_0(a \mid s) > 0$ for all $(s,a) \in \mathcal{S} \times \mathcal{A}$ and $\rho_0 > 0$ for all $s \in \mathcal{S}$. Let $\bar{\pi}$ denote a limit policy of MIAPO $\bar{\pi} := \lim_{k \to \infty} \pi_k$. Then:
\begin{enumerate}
    \item $\bar{\pi}(a \mid s) A_{\bar{\pi}}(s,a) = 0$ for all $(s,a) \in \mathcal{S} \times \mathcal{A}$.
    \item  $A_{\bar{\pi}}(s,a) \ge 0$ for all $(s,a) \in \mathcal{S} \times \mathcal{A}$.
    \item  $\bar{\pi}$ globally minimizes $\eta(\widetilde{\pi})$.
\end{enumerate}
\end{theorem}
\noindent\textit{Proof.} See Appendix~\ref{app:global} for the proof.

\section{Parameterized Policy and Practical Implementation}
\label{sec:parameterized}
While replacing sums with integrals preserves the underlying policy-space identities, moving from exact tabular iterates to neural policies $\{\pi_\theta\}$, where $\theta$ denotes the parameters of the underlying policy neural network, over discrete or continuous state--action spaces requires practical implementation choices. As in \citet{schulman2015trpo}, neural implementations operate over a restricted parameter class $\{\pi_\theta\}$ using finite trajectory samples.

For MIAPO, a natural way to form a neural actor objective for $\theta$ is to substitute $\tilde{\pi} = \pi_\theta$ and $\pi = \pi_{\text{old}}$ in (\ref{eq:miapo_surrogate}) (after dropping terms independent of $\theta$ and switching to general state and action variables):
    \begin{equation}
        \mathcal{L}_{\text{actor}}(\theta)
        = \mathbb{E}_{s \sim \rho_{\pi_{\text{old}}}, a \sim \pi_{{\text{old}}} }\!\left[ w_{\pi_{\text{old}}}(s,a)\,\log \pi_\theta(a\mid s) \right],
        \label{eq:actor}
    \end{equation}
    where $w_{\pi_{\text{old}}}(s,a) =  A_{\pi_{\text{old}}}(s,a) - \frac{\epsilon_{\pi_{\text{old}}} } {\alpha}\le 0$.

 The criterion in (\ref{eq:actor}) can also be motivated by distilling the policy obtained via the MIAPO update in (\ref{eq:miapo_update}) to the neural policy ~\citep{hinton}. Let $\pi^{\text{MIAPO}}(a \mid s) = \pi_{\text{old}}(a \mid s)\!\left(1 - \alpha \frac{A_{\pi_{\text{old}}}(s,a)}{\epsilon_{\pi_{\text{old}}} }\right)$. Then the policy distillation procedure suggests minimizing the following expected KL divergence between $\pi^{\text{MIAPO}}(a \mid s)$ and $\pi_{\theta}(a \mid s)$:
    \begin{align}
    \label{eq:36}
        \mathcal{L}_{\text{KL}}(\theta)
        &= \mathbb{E}_{s \sim \rho_{\pi_{\text{old}}}}\!\left[
            D_{\mathrm{KL}}\!\bigl(\pi^{\text{MIAPO}}(\cdot \mid s) \,\|\, \pi_\theta(\cdot \mid s)\bigr)
        \right] \nonumber \\
        &= \text{constant}
           - \mathbb{E}_{s \sim \rho_{\pi_{\text{old}}}, a \sim \pi^{{\text{MIAPO}}} } \left[\pi^{\text{MIAPO}}(a \mid s)\log \pi_\theta(a \mid s)\right].
    \end{align}
Substituting the above expression for $\pi^{\text{MIAPO}}(a \mid s)$ in (\ref{eq:36}) yields:
\begin{align}
    \mathcal{L}_{\text{KL}}(\theta)
    &= -\mathbb{E}_{s \sim \rho_{\pi_{\text{old}}}, a \sim \pi_{{\text{old}}} } \left[\left(1 - \alpha \frac{A_{\pi_{\text{old}}}(s,a)}{\epsilon_{\pi_{\text{old}}}}\right)\log \pi_\theta(a \mid s) \right]+ \textrm{constant} \nonumber \\
    &= \frac{ \alpha }{\epsilon_{\pi_{\text{old}}}}\mathcal{L}_{\text{actor}}(\theta) + \textrm{constant}
\end{align}

Thus distilling the analytical MIAPO policy to the neural policy is equivalent to using (\ref{eq:actor}) for neural policy training. Consequently calling MIPAO the neural policy update obtained via training the actor network using (\ref{eq:actor}) is indeed appropriate.

Given $T$ samples from a rollout based on $\pi_{\textrm{old}}$, $\epsilon_{\pi_{\text{old}}}$ is estimated empirically as $\max_{1\le t\le T}|\hat{A}(s_t,a_t)|$, where $\hat{A}(s_t,a_t)$ denotes the estimated advantage. A separate critic network $V_\phi(s)$ provides baseline estimates, and advantages $\hat{A}(s_t,a_t)$ are computed from the rollout using the Generalized Advantage Estimation (GAE) procedure \citep{schulman2015gae}. Using the estimates $\hat{A}(s_t,a_t)$ and $\epsilon_{\pi_{\text{old}}}$ we generate a policy update by minimizing the following rollout-based function (which follows from (\ref{eq:actor})):
\begin{eqnarray}
    \min_{\theta}\; \mathcal L_{\rm actor}(\theta)
&:= \sum_{t=1}^T
\hat{A}(s_t,a_t)
\log\pi_\theta(a_t\mid s_t) + \frac{\epsilon_{\pi_{\text{old}}}}{\alpha} \sum_{t=1}^T \underbrace{\mathbb{E}_{a \sim \pi_{{\text{old}}} }\! \, \left[\log \frac{\pi_{\theta_{\text{old}}}(a \mid s_t)} {\pi_\theta(a\mid s_t)}\right] }_{\left[D_{\mathrm{KL}}\!\bigl({\pi_{\theta_{\text{old}}}( \cdot \mid s_t)} \,\|\, \pi_\theta(\cdot \mid s_t)\bigr)
        \right]} 
\label{eq:miapo_actor_fit}
\end{eqnarray}
where the second term, which is the KL divergence between ${\pi_{\theta_{\text{old}}}(a\mid s_t)}$ and ${\pi_\theta(a\mid s_t)}$ can be calculated exactly for any $s_t$ and $\theta$. Both the loss function and the penalty as well as the weight in (\ref{eq:miapo_actor_fit}) have naturally followed from the MM approach with minimal intervention by the authors. Furthermore, the surrogate function in (\ref{eq:miapo_actor_fit}) is free of hyperparameters. The pseudocode for the steps of the parameterized MIAPO update is given in Algorithm \ref{alg:miapo}.

\begin{algorithm}[!t]
\caption{MIAPO: Actor-Critic style}
\label{alg:miapo}
\begin{algorithmic}[1]
\STATE \textbf{Input:} Policy and value returns: actor $\pi_\theta$, critic $V_\phi$, actor and critic learning rates
\WHILE{not converged}
    \STATE Collect data: $\{s_t,a_t,c_t\}_{t=1}^T$ using $\pi_\theta$
    \STATE  $\pi_{\theta_{\rm old}} \leftarrow \pi_{\theta}$, $V_{\phi_{\text{old}}} \leftarrow V_{\phi}$.
    \STATE Estimate $\widehat A(s_t,a_t)$ using GAE
    \STATE Estimate $\widehat V(s_t)$
    \STATE Fit the actor by minimizing
    $\mathcal L_{\rm actor}(\theta)$ in (\ref{eq:miapo_actor_fit}) and obtain $\pi_{\theta}$
    \STATE Update the critic by minimizing
    $\mathcal L_{\rm critic}(\phi)
    =\frac{1}{T}\sum_t(V_\phi(s_t)-\widehat V(s_t))^2$ and obtain $\phi$.
\ENDWHILE
\end{algorithmic}
\end{algorithm}

\section{Numerical Experiments}
\label{sec:experiments}

We evaluate the performance of the propsed policy optimization algorithm in three experimental settings: (i) finite MDPs, (ii) classic reinforcement learning benchmarks, and (iii) Atari environments. The experiments examine the performance under different levels of model access, state representations, and action-space structures.

For finite MDPs, we consider the model-based case. The classic reinforcement learning benchmarks comprise discrete-action tasks with continuous state observations and continuous-action control tasks with continuous state observations. We further evaluate the methods on Atari environments, which involve high-dimensional visual observations and discrete action spaces.

We compare MIAPO with PPO~\citep{schulman2017ppo} and SPO ~\citep{xie2025simple}. All three algorithms are evaluated within a common training framework, using consistent network architectures, environment interfaces, training protocols, and hyperparameters (mentioned in Table ~\ref{tab:hyperparameters}). The experiments use Gymnasium~\citep{towers2024gymnasium} for environment interaction, the MuJoCo benchmark suite~\citep{todorov2012mujoco} for continuous-control tasks, and the Arcade Learning Environment (Atari)~\citep{bellemare2013arcade} for discrete-control tasks.

\subsection{Model-Based MDP}
\label{sec:complex_mdp}

We first evaluate the optimization methods on a structured, model-
based finite MDP with finite state and action spaces. The model-based MIAPO procedure is summarised in Algorithm~\ref{alg:miapo-model-based}, while a brief description of different parameter settings used in this simulation is given in Appendix \ref{subsec:model_based_mdp}. 
Note that although in the main body of the paper we discuss the problem of minimizing the expected discounted cost, in the figures and tables we show the expected discounted rewards (the conversion from cost to rewards is discussed in Appendix \ref{subsec:model_based_mdp}).  Figure~\ref{fig:model_based_convergence} shows the convergence behavior, while Table~\ref{tab:model_based_comparison} summarizes the objective values (where $J(\pi)$ denotes the expected discounted reward) at selected iterations and at convergence as well as optimality gaps, runtimes, and speedups relative to PPO. It can be seen from the figure and table that MIAPO converges swiftly to the global optimum, while both PPO and SPO exhibit slow convergence and fail to converge to the global optimum.

\begin{figure}[b]
    \centering
    \begin{subfigure}[t]{0.32\linewidth}
        \centering
        \includegraphics[width=\linewidth]
        {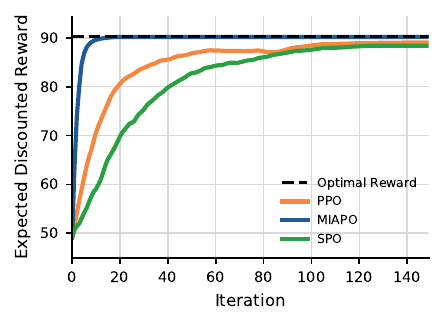}
        \caption{$|\mathcal{S}| \times |\mathcal{A}| = 5 \times 5$}
        \label{fig:modle-based5x5}
    \end{subfigure}
    \hfill
    \begin{subfigure}[t]{0.32\linewidth}
        \centering
        \includegraphics[width=\linewidth]
        {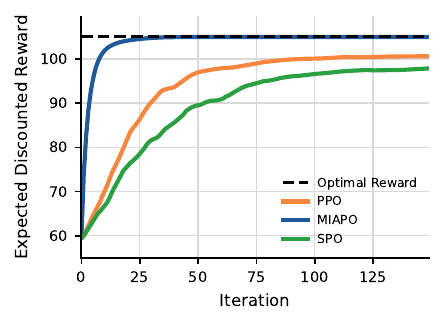}
        \caption{$|\mathcal{S}| \times |\mathcal{A}| = 10 \times 10$}
        \label{fig:modle-based10x10}
    \end{subfigure}
    \hfill
    \begin{subfigure}[t]{0.32\linewidth}
        \centering
        \includegraphics[width=\linewidth]
        {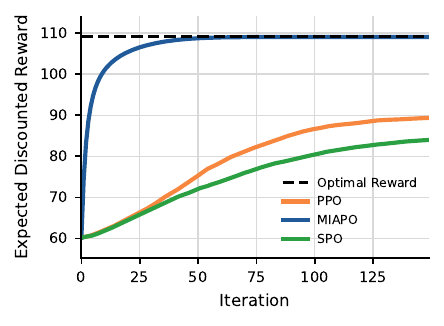}
        \caption{$|\mathcal{S}| \times |\mathcal{A}| = 100 \times 100$}
        \label{fig:modle-based100x100}
    \end{subfigure}
    \caption{Convergence of the expected discounted objective for PPO, SPO, and MIAPO for different MDP dimensions.}
    \label{fig:model_based_convergence}
\end{figure}

\begin{table}[!htbp]
\centering
\scriptsize
\setlength{\tabcolsep}{2.5pt}
\renewcommand{\arraystretch}{1.25}
\resizebox{\linewidth}{!}{%
\begin{tabular}{clrrrrrrrr}
\toprule
\textbf{Dimension} & \textbf{Method} & $J(\pi_0)$ & $J(\pi_{30})$ & $J(\pi_{90})$ & $J(\pi_{150})$ & \textbf{Iterations} & \textbf{Gap} & \textbf{Time (ms)} & \textbf{Speedup} \\
\midrule
$5\times5$
 & PPO & 49.0734 & 83.6540 & 87.5595 & 89.0616 & 150 & -1.1531 & 2036.533 & 1.00$\times$ \\
 & \textbf{MIAPO} & \textbf{49.0734} & \textbf{90.2173} & \textbf{90.2173} & \textbf{90.2173} & \textbf{21} & \textbf{0.0000} & \textbf{0.951} & \textbf{2141.46$\times$} \\
 & SPO & 49.0734 & 74.8654 & 86.9631 & 88.4034 & 150 & -1.8116 & 2705.481 & 0.75$\times$ \\
\midrule
$10\times10$
 & PPO & 59.5598 & 89.6175 & 99.8803 & 100.6137 & 150 & -4.3720 & 1214.280 & 1.00$\times$ \\
 & \textbf{MIAPO} & \textbf{59.5597} & \textbf{104.7248} & \textbf{104.9923} & \textbf{104.9923} & \textbf{51} & \textbf{0.0000} & \textbf{5.808} & \textbf{209.07$\times$} \\
 & SPO & 59.5598 & 81.2121 & 96.0101 & 97.8688 & 150 & -7.1037 & 673.648 & 1.80$\times$ \\
\midrule
$100\times100$
 & PPO & 60.1784 & 67.5499 & 85.0490 & 89.4575 & 150 & -19.6032 & 1633.326 & 1.00$\times$ \\
 & \textbf{MIAPO} & \textbf{60.1785} & \textbf{107.1930} & \textbf{109.0842} & \textbf{109.0886} & \textbf{142} & \textbf{0.0000} & \textbf{130.537} & \textbf{12.51$\times$} \\
 & SPO & 60.1784 & 66.8906 & 79.4017 & 84.1309 & 150 & -24.9314 & 1697.357 & 0.96$\times$ \\
\bottomrule
\end{tabular}%
}
\caption{Comparison of policy optimization methods across different MDP dimensions.}
\label{tab:model_based_comparison}
\end{table}

\subsection{Classic Reinforcement Learning Benchmarks}
\label{sec:classic_benchmarks}

We evaluate MIAPO, PPO, and SPO on standard reinforcement learning benchmarks to assess their performance across different state and action-space representations. We consider two task categories: discrete actions with continuous state observations, and continuous actions with continuous state observations. All methods follow an interaction-based training framework, in which agents collect trajectories, estimate advantages, and update their policies using the respective optimization methods. A brief description of the environments used in this subsection is given in Appendix \ref{app:app}.

\subsubsection{Discrete Actions with Continuous State Observations}
\label{subsec:discrete_continuous_state}

\begin{figure}[b]
    \centering
    \begin{subfigure}[t]{0.32\linewidth}
        \centering
        \includegraphics[width=\linewidth]
        {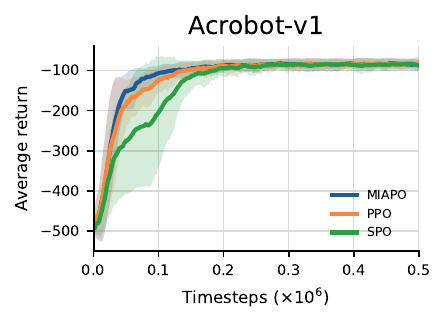}
        \caption{Acrobot-v1}
        \label{fig:acrobot}
    \end{subfigure}
    \hfill
    \begin{subfigure}[t]{0.32\linewidth}
        \centering
        \includegraphics[width=\linewidth]
        {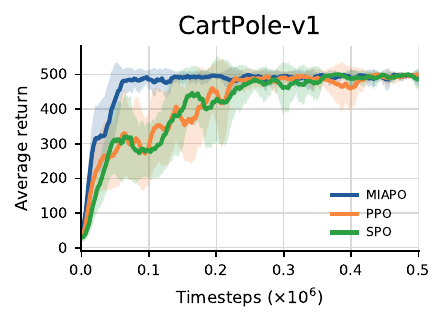}
        \caption{CartPole-v1}
        \label{fig:cartpole}
    \end{subfigure}
    \hfill
    \begin{subfigure}[t]{0.32\linewidth}
        \centering
        \includegraphics[width=\linewidth]
        {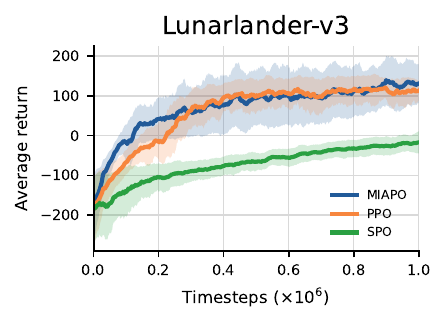}
        \caption{LunarLander-v3}
        \label{fig:lunarlander}
    \end{subfigure}
    
    \caption{Comparison of PPO, SPO, and MIAPO on discrete-action
    reinforcement learning environments with continuous-valued
    state observations. The mean and standard deviation are shown for 5 random seeds.}
    \label{fig:discrete_results}
\end{figure}

We consider CartPole-v1, LunarLander-v3, and Acrobot-v1
~\citep{towers2024gymnasium}, which feature continuous-valued
state observations and finite action spaces. The policy maps
each state observation to a probability distribution over the
available actions. Here PPO, SPO and MIAPO use gradient-based policy
updates based on the estimated advantages. Figure~\ref{fig:discrete_results} presents
the performance for the three environments and
five random seeds.

\subsubsection{Continuous Actions with Continuous State Observations}
\label{subsec:continuous_control}

\begin{figure}[!t]
    \centering
    \includegraphics[width=0.98\linewidth]
    {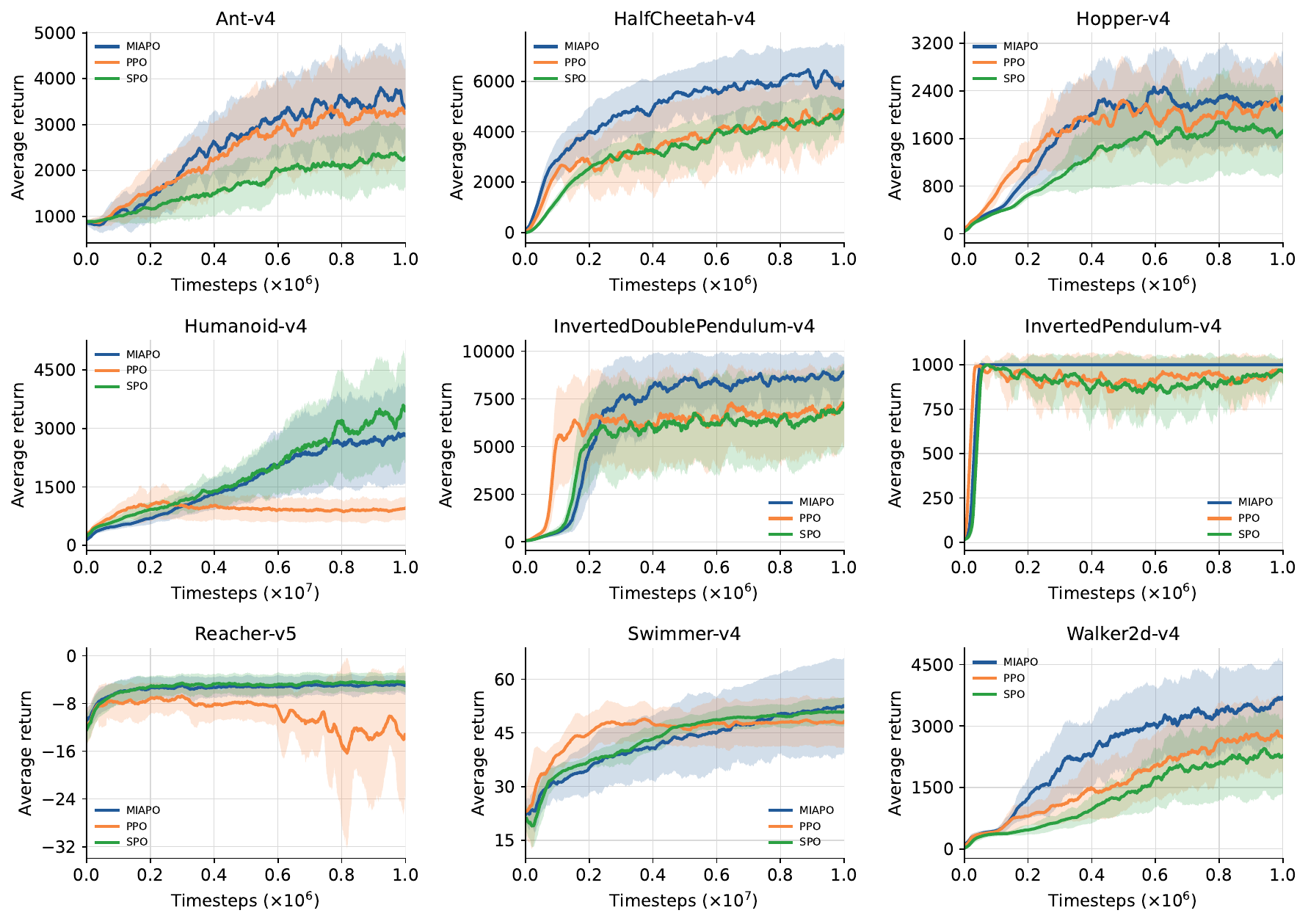}
    \caption{Performance of PPO, SPO, and MIAPO on continuous-action MuJoCo environments. The mean and standard deviation are shown for 5 random seeds.}
    \label{fig:continuous_results}
\end{figure}

We further evaluate the methods on nine MuJoCo continuous-control environments~\citep{todorov2012mujoco}: Hopper-v4, Walker2d-v4, HalfCheetah-v4, Ant-v4, InvertedDoublePendulum-v4, InvertedPendulum-v4, Swimmer-v4, Reacher-v4 and Humanoid-v4. These tasks involve continuous state observations and require policies to generate continuous-valued control actions. Figure~\ref{fig:continuous_results}
shows the performance across the selected environments and multiple random seeds. For a numerical comparison of the classic control and MuJoCo experiments, Table~\ref{tab:classic_results} reports the average
performance of PPO, MIAPO, and SPO averaged over the final 10\% of training for five random seeds. The figure and table show that MIAPO achieves competitive performance across these environments, outperforming PPO and SPO in several cases while achieving similar performance in others.

\begin{table}[!t]
    \centering
    \begin{tabular}{llccc}
    \toprule
    Environment & PPO & MIAPO & SPO \\
    \midrule
    Acrobot-v1 & -85.1 & \textbf{-84.3} & -85.2 \\
    Ant-v4 & 3108.3 & \textbf{3495.0} & 2233.9 \\
    CartPole-v1 & 491.9 & \textbf{495.3} & 494.2 \\
    HalfCheetah-v4 & 4572.3 & \textbf{6013.6} & 4519.1 \\
    Hopper-v4 & 1950.6 & \textbf{2027.2} & 1621.5 \\
    LunarLander-v3 & 114.1 & \textbf{121.0} & -21.7 \\
    Reacher-v5 & -12.2 & -4.9 & \textbf{-4.4} \\
    InvertedDoublePendulum-v4 & 5774.3 & \textbf{7971.0} & 5374.1 \\
    InvertedPendulum-v4 & 899.9 & \textbf{1000.0} & 890.8 \\
    Walker2d-v4 & 2502.1 & \textbf{3236.8} & 2052.4 \\
    Swimmer-v4 & 48.0 & \textbf{51.8} & 50.8 \\
    Humanoid-v4 & 912.8 & 2659.4 & \textbf{3138.0} \\
    \bottomrule
    \end{tabular}
    \caption{Comparison of PPO, MIAPO, and SPO over the final 10\% of training for five random seeds on classic control and MuJoCo environments.}
    \label{tab:classic_results}
\end{table}

\subsection{Atari Benchmark}
\label{sec:atari_benchmark}

Finally, we evaluate MIAPO, PPO, and SPO on Atari environments \citep{bellemare2013arcade},
which involve high-dimensional image observations and discrete
action spaces. Unlike the classic control and MuJoCo tasks,
these environments require the policy to learn directly from
visual observations, providing a more challenging setting for
evaluating policy optimization methods.

The experiments are conducted for $16$ Atari environments:
Alien-v4, Atlantis-v4, BattleZone-v4, Bowling-v4, Breakout-v4, Centipede-v4, CrazyClimber-v4, Defender-v4, Gopher-v4, IceHockey-v4, JourneyEscape-v4, KungFuMaster-v4, Pong-v4, Pooyan-v4, Tennis-v4, and TimePilot-v4.
The methods use the default convolutional neural network architecture and are evaluated across three random seeds.

During training, the agent receives image observations from
the environment and selects actions from the available discrete
action space. The collected trajectories are used to estimate
the advantages, after which the policy is updated using the corresponding policy optimization method. 

\begin{figure}[!b]
    \centering
    \includegraphics[width=\linewidth]
    {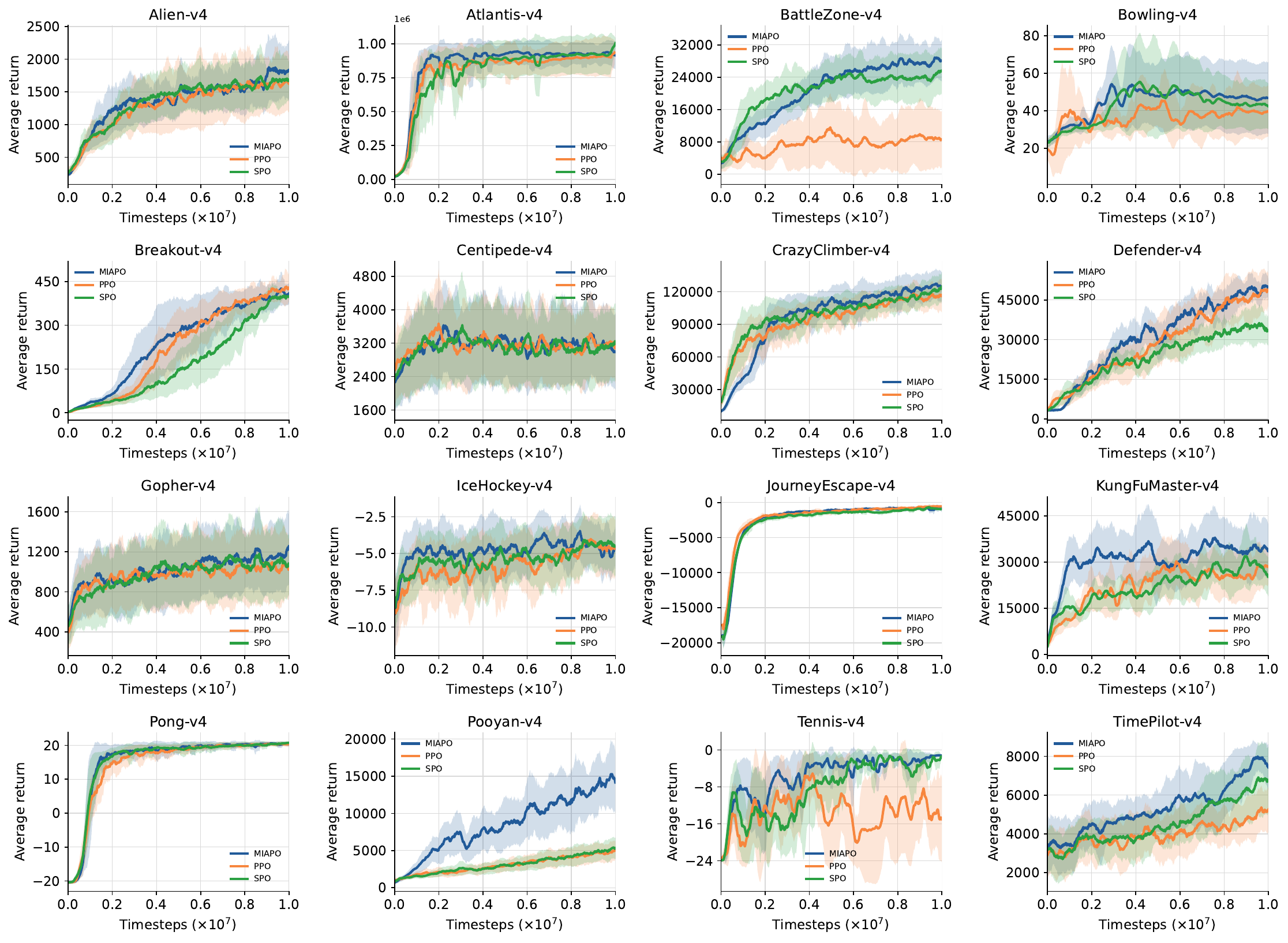}
    \caption{Performance of MIAPO, PPO, and SPO on 16 selected Atari environments using
the default CNN architecture. The mean and standard deviation are shown for three random
seeds.}
    \label{fig:atari_results}
\end{figure}

Figure~\ref{fig:atari_results} and Table ~\ref{tab:atari_results} presents the training performance of MIAPO, PPO, and SPO across the Atari tasks. As can be seen, MIAPO performs better than PPO and SPO on several of the Atari tasks.

\subsubsection{Policy Update Magnitude: Ratio Deviation}
\label{subsec:ratio_deviation}

In addition to evaluating the learning performance, we examine
the magnitude of policy changes during training using the
average ratio deviation of sampled action probabilities.
This metric measures the deviation of the sampled
action-probability ratios from unity and provides an indication
of how much the policy changes between successive updates.

\begin{figure}[!t]
    \centering
    \includegraphics[width=\linewidth]{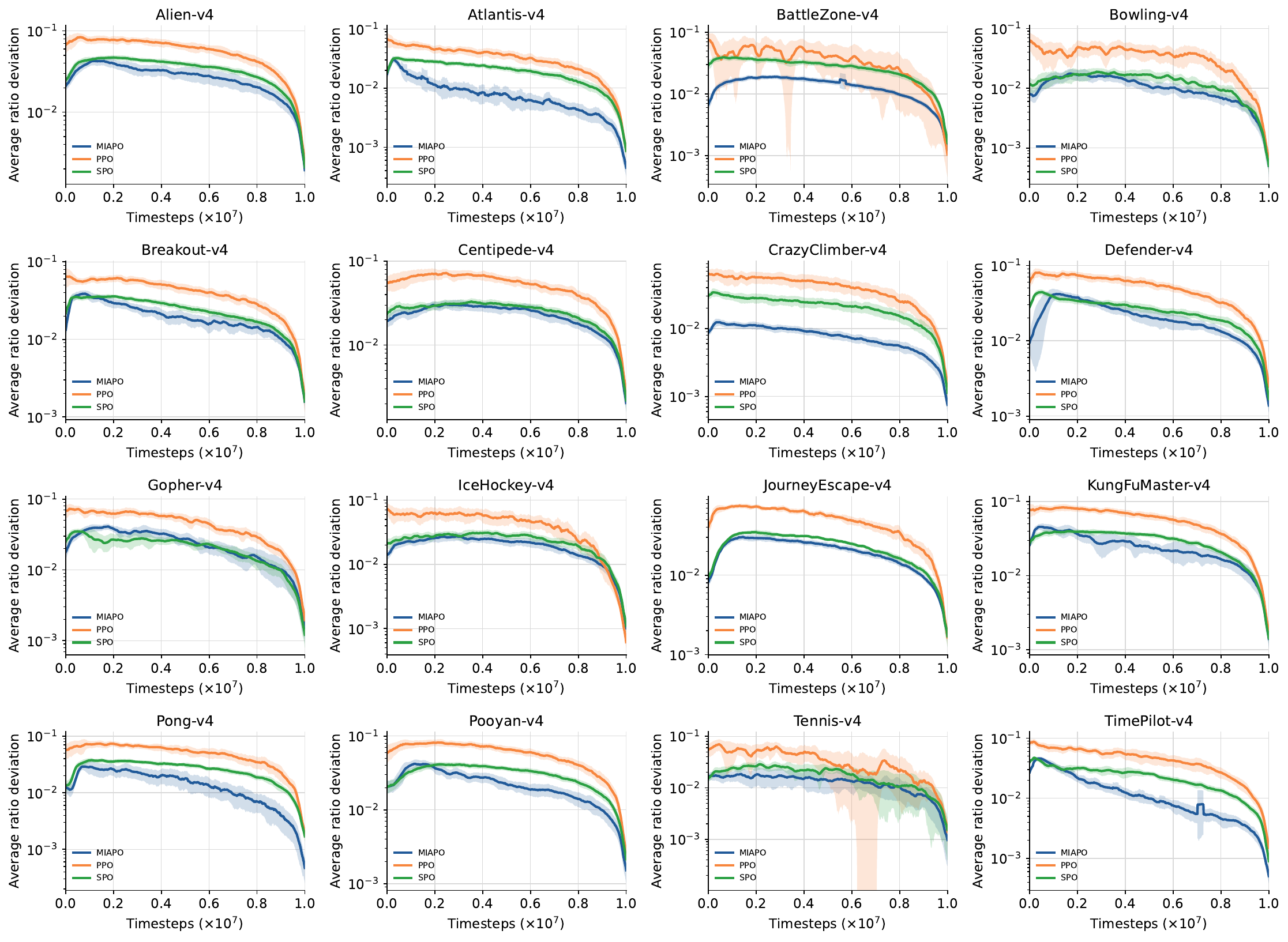}
    \caption{Performance of MIAPO, PPO, and SPO on 16 selected Atari environments using
the default CNN architecture. The average ratio deviation is shown for three
random seed.}
    \label{fig:atari_ratio_deviation}
\end{figure}

Figure~\ref{fig:atari_ratio_deviation} presents the average ratio deviation of PPO, SPO, and MIAPO for selected Atari
environments and three random seeds, \ie
\[
\Delta_{\mathrm{ratio}}(\theta)
=
\frac{1}{3}
\sum_{k=1}^{3}
\left[
\frac{1}{T_k}
\sum_{t=1}^{T_{k}}
\left|r_t^{(k)}(\theta)-1\right|
\right]\]
where $T_k$ denotes the number of time steps for the $k-$th seed. A ratio closer to unity
indicates a smaller change in the probability assigned to the
sampled action between successive policies.
The consistently lower average ratio deviation observed for
MIAPO in these experiments indicates stable policy
updates, with sampled action-probability ratios remaining closer
to unity throughout training. This suggests that MIAPO moderates
the magnitude of policy changes while maintaining competitive
learning performance.

\begin{table}[!t]
\centering
\scriptsize
\renewcommand{\arraystretch}{1.15}
\setlength{\tabcolsep}{3pt}

\resizebox{\linewidth}{!}{%
\begin{tabular}{@{}ccccccc@{}}
\toprule
& \multicolumn{2}{c}{\textbf{PPO}}
& \multicolumn{2}{c}{\textbf{MIAPO}}
& \multicolumn{2}{c}{\textbf{SPO}} \\
\cmidrule(lr){2-3}
\cmidrule(lr){4-5}
\cmidrule(lr){6-7}
\textbf{Environment}
& \textbf{Avg. Return} & \textbf{Ratio Dev.}
& \textbf{Avg. Return} & \textbf{Ratio Dev.}
& \textbf{Avg. Return} & \textbf{Ratio Dev.} \\
\midrule
Alien-v4
& 1635.0 & 0.015 & \textbf{1788.2} & \textbf{0.009} & 1652.0 & 0.011 \\
Atlantis-v4
& 904993.2 & 0.006 & \textbf{925495.7} & \textbf{0.002} & 921118.4 & 0.005 \\
BattleZone-v4
& 8978.2 & 0.006 & \textbf{27580.0} & \textbf{0.004} & 24101.8 & 0.008 \\
Bowling-v4
& 39.2 & 0.005 & \textbf{46.7} & \textbf{0.003} & 43.0 & 0.008 \\
Breakout-v4
& \textbf{397.4} & 0.011 & 391.6 & \textbf{0.006} & 321.1 & 0.008 \\
Centipede-v4
& 3166.5 & 0.015 & \textbf{3170.6} & \textbf{0.008} & 3143.7 & 0.009 \\
CrazyClimber-v4
& 114625.8 & 0.009 & \textbf{124877.5} & \textbf{0.003} & 119827.4 & 0.006 \\
Defender-v4
& 46829.5 & 0.012 & \textbf{48405.4} & \textbf{0.006} & 35082.3 & 0.008 \\
Gopher-v4
& 1072.0 & 0.010 & \textbf{1159.6} & 0.006 & 1083.0 & \textbf{0.005} \\
IceHockey-v4
& -4.6 & \textbf{0.005} & -4.7 & 0.005 & \textbf{-4.4} & 0.006 \\
JourneyEscape-v4
& \textbf{-592.4} & 0.011 & -882.6 & \textbf{0.006} & -884.4 & 0.007 \\
KungFuMaster-v4
& 27125.3 & 0.011 & \textbf{34325.6} & \textbf{0.007} & 29105.0 & \textbf{0.007} \\
Pong-v4
& 20.3 & 0.012 & 20.4 & \textbf{0.002} & \textbf{20.5} & 0.007 \\
Pooyan-v4
& 4732.2 & 0.015 & \textbf{13814.1} & \textbf{0.006} & 4969.6 & 0.010 \\
Tennis-v4
& -14.8 & 0.008 & \textbf{-1.7} & \textbf{0.004} & -3.6 & 0.005 \\
TimePilot-v4
& 5006.0 & 0.008 & \textbf{7645.8} & \textbf{0.002} & 6508.6 & 0.005 \\
\bottomrule
\end{tabular}%
}
\caption{Comparison of PPO, MIAPO, and SPO across 16 Atari environments. Average return and ratio deviation are calculated over the final 10\% of training across random seeds.}
\label{tab:atari_results}
\end{table}

\FloatBarrier

\section{Conclusion}
In this work, we have revisited policy optimization using the exact performance-difference identity without replacing the candidate-policy state-visitation distribution by that corresponding to the current policy. By shifting the advantage function and applying a supporting-hyperplane bound alongside a state-visitation KL inequality, we derived a tight-at-the-current-policy majorizing surrogate that is strictly tighter than the TRPO upper bound. The exact minimization of this majorizer yields a closed-form multiplicative update attenuated by a conservative scaling factor. Modifying this factor produced MIAPO, an MM-inspired multiplicative policy update.

In the exact policy space for finite discounted MDPs, we proved that MIAPO preserves simplex invariance and strict interior positivity, achieves expected-cost monotonic descent, and admits accumulation points that satisfy the condition for global optimality under full initial-state support. We then showed that direct surrogate parametrization and forward-KL projection onto the analytical MIAPO update lead to the same weighted advantage objective for neural policy. In several numerical experiments comparing MIAPO with PPO and SPO for model-based finite MDPs, classic control, MuJoCo locomotion, and Atari benchmarks, MIAPO was shown to converge faster and achieve zero optimality gap in model-based finite MDPs, while delivering better or at least competitive returns in deep reinforcement learning settings.


\acks{The work of Petre Stoica was supported by the Swedish Research Council (VR) via grant 2026-04854. The work of Aakash Arora was supported by the Anusandhan National
Research Foundation (ANRF) Prime Minister Early Career Research
under Grant ANRF/ECRG/2024/002571/ENS.}


\clearpage
\newpage

\appendix

\section{Proof of Performance difference formula
} \label{app:proof}

Consider two policies $\pi$ and $\tilde{\pi}$. We make the following assumptions:
\begin{description}
    \item[A1.] The initial state $s_0$ is drawn from the same distribution $\rho_0$ for both $\pi$ and $\tilde{\pi}$.
    \item[A2.] The functions $Q_\pi$, $V_\pi$, and $c$ are bounded.
\end{description}

To simplify the notation, we let $\mathbb{E}_{\tilde{\pi}}$ denote the expectation operator with respect to trajectories $(s_0, a_0, s_1, a_1, \dots)$ generated by following policy $\tilde{\pi}$. We want to prove the performance difference formulas (\ref{eq:og_performance_difference}) and (\ref{eq:performance_difference}).

Let the unnormalized discounted state-visitation frequency under policy $\tilde{\pi}$ be defined as in (\ref{visit}). As before the normalized function $(1 - \gamma)\rho_{\tilde{\pi}}(s)$ is the discounted state-visitation distribution. Note that for discrete state and action variables $s$ and $a$, we can rewrite the second term in (\ref{eq:og_performance_difference}) as:
\begin{equation*}
    \sum_{s, a} \sum_{t=0}^{\infty} \gamma^t \Pr\nolimits_{\tilde{\pi}}(s_t = s)\tilde{\pi}(a \mid s) A_\pi(s, a) = \sum_{s, a} \rho_{\tilde{\pi}}(s)\tilde{\pi}(a \mid s) A_\pi(s, a)
\end{equation*}
If $s$ and $a$ are continuous variables, then the second term in (\ref{eq:og_performance_difference}) can be expressed as:
\begin{equation*}
    \sum_{t=0}^{\infty} \gamma^t \mathbb{E}_{s \sim (1-\gamma) \rho_{\tilde{\pi}}} \mathbb{E}_{a \sim \tilde{\pi}(a \mid s)}\big[A_\pi(s, a)\big] = \frac{1}{1 - \gamma} \mathbb{E}_{s \sim (1-\gamma)\rho_{\tilde{\pi}}} \mathbb{E}_{a \sim \tilde{\pi}(a \mid s)}\big[A_\pi(s, a)\big]
\end{equation*}

We start the proof of (\ref{eq:og_performance_difference}) with the observation that (under Assumption \textbf{A1}):
\begin{equation*}
    \mathbb{E}_{\tilde{\pi}}[V_\pi(s_0)] = \mathbb{E}_{s_0 \sim \rho_0}[V_\pi(s_0)] = \eta(\pi)
\end{equation*}
Therefore, 
\begin{equation}
    \eta(\tilde{\pi}) - \eta(\pi) = \mathbb{E}_{\tilde{\pi}}\left[\sum_{t=0}^{\infty} \gamma^t c(s_t) - V_\pi(s_0)\right] \label{eq:diff_init}
\end{equation}

Under Assumption \textbf{A2}, we have that $\lim_{t \to \infty} \gamma^t V_\pi(s_t) = 0$, which means that we can write the second term in (\ref{eq:diff_init}) as:
\begin{align}
    -V_\pi(s_0) &= -V_\pi(s_0) + \gamma V_\pi(s_1) - \gamma V_\pi(s_1) + \gamma^2 V_\pi(s_2) - \cdots \nonumber \\
    &= \sum_{t=0}^{\infty} \left[\gamma^{t+1} V_\pi(s_{t+1}) - \gamma^t V_\pi(s_t)\right] \label{eq:telescope}
\end{align}

Inserting (\ref{eq:telescope}) into (\ref{eq:diff_init}) it follows that:
\begin{equation}
    \eta(\tilde{\pi}) - \eta(\pi) = \mathbb{E}_{\tilde{\pi}}\left[\sum_{t=0}^{\infty} \gamma^t \big(c(s_t) + \gamma V_\pi(s_{t+1}) - V_\pi(s_t)\big)\right] \label{eq:combined}
\end{equation}

Under Assumption \textbf{A2}, we can swap the infinite sum and the expectation in (\ref{eq:combined}) (by Fubini's theorem). Then, by the law of total expectation (\ie $\mathbb{E}[X] = \mathbb{E}_Y\big[\mathbb{E}[X \mid Y]\big]$), we have that:
\begin{align}
    \mathbb{E}_{\tilde{\pi}}\big[c(s_t) + \gamma V_\pi(s_{t+1})\big] 
    &= \mathbb{E}_{s_t, a_t \sim \tilde{\pi}} \mathbb{E}_{s_{t+1} \sim P(\cdot \mid s_t, a_t)}\big[c(s_t) + \gamma V_\pi(s_{t+1}) \mid s_t, a_t\big] \nonumber \\
    &= \mathbb{E}_{\tilde{\pi}}\Big[c(s_t) + \gamma \mathbb{E}_{s_{t+1}}[V_\pi(s_{t+1})]\Big] \nonumber \\
    &= \mathbb{E}_{\tilde{\pi}}\mathbb{E}_{s_{t+1},a_{t+1}, \cdots}\Big[\sum_{l=0}^\infty \gamma^l c(s_{t+l})\Big] \nonumber \\
    &= \mathbb{E}_{\tilde{\pi}}\big[Q_\pi(s_t, a_t)\big] \label{eq:q_step}
\end{align}
where we also used the fact that $s_{t+1}$ depends only on $(s_t, a_t)$ and not on the policy $\tilde{\pi}$. Finally inserting (\ref{eq:q_step}) into (\ref{eq:combined}) we get  (\ref{eq:og_performance_difference}).
\section{MM surrogate derivation}\label{app:direct-majorization}
For any $z \geq 0$
\begin{equation}
z
\geq
 \left(1+\log z\right).
\label{eq:x_y_supporting_hyperplane}
\end{equation}
Defining $z$ as,
\begin{equation}
z
= \frac{\rho_{\tilde{\pi}}(s)\tilde{\pi}(a\mid s)}
{\rho_{\pi}(s)\pi(a\mid s)}.
\label{eq:x_y_definition}
\end{equation}
we get
\begin{equation}
\rho_{\tilde{\pi}}(s)\tilde{\pi}(a\mid s)
\geq
\rho_{\pi}(s)\pi(a\mid s)
\left[
1+
\log
\frac{
\rho_{\tilde{\pi}}(s)\tilde{\pi}(a\mid s)
}{
\rho_{\pi}(s)\pi(a\mid s)
}
\right].
\label{eq:ratio_majorization}
\end{equation}
Because $w_{\pi}(s,a)\leq0$, multiplying~(\ref{eq:ratio_majorization}) by
$w_{\pi}(s,a)$ reverses the inequality:
\begin{equation}
\rho_{\tilde{\pi}}(s)\tilde{\pi}(a\mid s)w_{\pi}(s,a)
\leq
\rho_{\pi}(s)\pi(a\mid s)w_{\pi}(s,a)
\left[
1+
\log
\frac{
\rho_{\tilde{\pi}}(s)\tilde{\pi}(a\mid s)
}{
\rho_{\pi}(s)\pi(a\mid s)
}
\right].
\label{eq:weighted_majorization}
\end{equation}
Now, summing over all states $s$ and actions $a$, we get (see (\ref{eq:T_shifted})):

\begin{equation}
\begin{aligned}
\eta(\tilde{\pi})
\leq\;&
\eta(\pi)
+
\sum_{s,a}
\rho_\pi(s)
\pi(a|s)
w_{\pi}(s,a)
\log
\frac{\tilde{\pi}(a|s)}
{\pi(a|s)}
\\
&+
\sum_{s,a}
\rho_\pi(s)
\pi(a|s)
w_{\pi}(s,a)
\log
\frac{\rho_{\tilde{\pi}}(s)}
{\rho_\pi(s)},
\label{eq:11}
\end{aligned}
\end{equation}
If we define the policy-dependent term by:

\[
T_{\mathrm{policy}}
=
    \sum_{s,a}
\rho_\pi(s)
\pi(a|s)
w_{\pi}(s,a)
\log\frac{\tilde{\pi}(a|s)}{\pi(a|s)}
\]
\\
and the visitation-dependent term by:
\begin{align}
T_{\mathrm{visit}}
&=
\sum_s
\rho_\pi(s)
\left[
\sum_a
\pi(a|s)
\left(
A_\pi(s,a)-\epsilon_{\pi}
\right)
\right]
\log
\frac{\rho_{\tilde{\pi}}(s)}
{\rho_\pi(s)} \nonumber \\
&=
-\epsilon_{\pi}
\sum_s
\rho_\pi(s)
\log
\frac{\rho_{\tilde{\pi}}(s)}
{\rho_\pi(s)}.
\end{align}
then the overall upper bound can be expressed as:
\[
    \eta(\tilde{\pi}) \leq \eta(\pi) + T_{\mathrm{visit}} + T_{\mathrm{policy}}
\]
Using (\ref{eq:unnormalized_visitation1}) we get:
\begin{align}
T_{\mathrm{visit}}
&=
-\frac{\epsilon_{\pi}}{1-\gamma}
\sum_s
d_\pi(s)
\log
\frac{d_{\tilde{\pi}}(s)}
{d_\pi(s)} \nonumber\\
&=
\frac{\epsilon_{\pi}}{1-\gamma}
D_{\mathrm{KL}}
\left(
d_\pi
\middle\|
d_{\tilde{\pi}}
\right).
\end{align}
Thus (\ref{eq:11}) becomes,
\begin{equation}
    \eta(\tilde{\pi}) 
    \leq 
    \eta(\pi)
    +
    \sum_{s,a}
\rho_\pi(s)
\pi(a|s)
w_{\pi}(s,a)
\log\frac{\tilde{\pi}(a|s)}{\pi(a|s)}
    +
    \frac{\epsilon_{\pi}}{1-\gamma}
    D_{\mathrm{KL}}
    \left(
    d_\pi
    \middle\|
    d_{\tilde{\pi}}
    \right).
    \label{eq:mid}
\end{equation}

Since computing the KL divergence between the normalized discounted state-visitation frequencies of the old and new policies is expensive, we further upper-bound it in terms of the old and new policies as follows.

Let $\nu_t = (1-\gamma)\gamma^t$. Then:
\begin{equation}
\sum_{t=0}^\infty \nu_t = \sum_{t=0}^\infty (1-\gamma)\gamma^t = 1
\end{equation}
and
\begin{equation}
D_{\text{KL}}(d_\pi \parallel d_{\tilde{\pi}}) = \sum_{s} \left[ \left( \sum_{t=0}^\infty \nu_t \textrm{Pr}_\pi(s_t = s) \right) \log \frac{\sum_{t=0}^\infty \nu_t \textrm{Pr}_\pi(s_t = s)}{\sum_{t=0}^\infty \nu_t \textrm{Pr}_{\tilde{\pi}}(s_t = s)} \right]
\end{equation}
The function $f(u, v) = u \log(u/v)$ is convex, therefore by Jensen's inequality applied to the above equation we get:
\begin{equation}
D_{\text{KL}}(d_\pi \parallel d_{\tilde{\pi}}) \leq \sum_{s} \sum_{t=0}^\infty \nu_t \left[ \textrm{Pr}_\pi(s_t = s) \log \frac{\textrm{Pr}_\pi(s_t = s)}{\textrm{Pr}_{\tilde{\pi}}(s_t = s)} \right]
\end{equation}
Swapping the order of summation,
\begin{align}
\label{eq:55}
D_{\text{KL}}(d_\pi \parallel d_{\tilde{\pi}}) &\leq \sum_{t=0}^\infty \nu_t \sum_{s} \textrm{Pr}_\pi(s_t = s) \log \frac{\textrm{Pr}_\pi(s_t = s)}{\textrm{Pr}_{\tilde{\pi}}(s_t = s)} \nonumber\\
&= \sum_{t=0}^\infty (1-\gamma)\gamma^t D_{\text{KL}}\left(\textrm{Pr}_\pi(s_t) \parallel \textrm{Pr}_{\tilde{\pi}}(s_t)\right)
\end{align}
Let $\tau_t = (s_0, a_0, s_1, a_1, \dots, s_t)$ represent the state-action trajectory up to time step $t$. By the data processing inequality, the KL divergence between the marginal distributions of the final states cannot exceed the KL divergence between the full generating trajectory distributions:
\begin{equation}
D_{\text{KL}}\left(\textrm{Pr}_\pi(s_t) \parallel \textrm{Pr}_{\tilde{\pi}}(s_t)\right) \leq D_{\text{KL}}\left(\textrm{Pr}_\pi(\tau_t) \parallel \textrm{Pr}_{\tilde{\pi}}(\tau_t)\right)
\label{eq: data_processing}
\end{equation}
where
\begin{equation}
\textrm{Pr}_\pi(\tau_t) = \rho_0(s_0) \prod_{k=0}^{t-1} \pi(a_k \mid s_k) P(s_{k+1} \mid s_k, a_k)
\end{equation}
Expanding the KL divergence of the trajectories reveals that environmental dynamics and initial conditions cancel out from the log-ratio:

\begin{align}
D_{\text{KL}}\left(\textrm{Pr}_\pi(\tau_t) \parallel \textrm{Pr}_{\tilde{\pi}}(\tau_t)\right) &= \mathbb{E}_{\tau_t \sim \textrm{Pr}_\pi} \left[ \log \frac{\rho_0(s_0) \prod_{k=0}^{t-1} \pi(a_k \mid s_k) P(s_{k+1} \mid s_k, a_k)}{\rho_0(s_0) \prod_{k=0}^{t-1} \tilde{\pi}(a_k \mid s_k) P(s_{k+1} \mid s_k, a_k)} \right] \nonumber\\
&= \mathbb{E}_{\tau_t \sim \textrm{Pr}_\pi} \left[ \sum_{k=0}^{t-1} \log \frac{\pi(a_k \mid s_k)}{\tilde{\pi}(a_k \mid s_k)} \right] \nonumber \\
&= \sum_{k=0}^{t-1} \mathbb{E}_{s_k \sim \textrm{Pr}_\pi} \left[ \mathbb{E}_{a_k \sim \pi(\cdot \mid s_k)} \left[ \log \frac{\pi(a_k \mid s_k)}{\tilde{\pi}(a_k \mid s_k)} \right] \right] \nonumber \\
&= \sum_{k=0}^{t-1} \mathbb{E}_{s_k \sim \textrm{Pr}_\pi} \left[ D_{\text{KL}}(\pi(\cdot \mid s_k) \parallel \tilde{\pi}(\cdot \mid s_k)) \right]
\label{eq: trajectory-KL}
\end{align}
Therefore, by substituting (\ref{eq: trajectory-KL}) into (\ref{eq: data_processing}) and then in (\ref{eq:55}), we get
\begin{equation}
D_{\text{KL}}(d_\pi \parallel d_{\tilde{\pi}}) \leq \sum_{t=0}^\infty (1-\gamma)\gamma^t \sum_{k=0}^{t-1} \mathbb{E}_{s_k \sim \textrm{Pr}_\pi} \left[ D_{\text{KL}}(\pi(\cdot \mid s_k) \parallel \tilde{\pi}(\cdot \mid s_k)) \right]
\end{equation}
We swap the order of the indices $t$ and $k$. The double summation limits change from $\sum_{t=0}^\infty \sum_{k=0}^{t-1}$ to $\sum_{k=0}^\infty \sum_{t=k+1}^\infty$:
\begin{equation}
D_{\text{KL}}(d_\pi \parallel d_{\tilde{\pi}}) \leq \sum_{k=0}^\infty \left( \sum_{t=k+1}^\infty (1-\gamma)\gamma^t \right) \mathbb{E}_{s_k \sim \textrm{Pr}_\pi} \left[ D_{\text{KL}}(\pi(\cdot \mid s_k) \parallel \tilde{\pi}(\cdot \mid s_k)) \right]
\label{eq:60}
\end{equation}
Evaluating the inner infinite geometric series over $t$ gives:
\begin{equation}
\sum_{t=k+1}^\infty (1-\gamma)\gamma^t = (1-\gamma) \frac{\gamma^{k+1}}{1-\gamma} = \gamma^{k+1}
\label{eq:61}
\end{equation}
Plugging (\ref{eq:61}) back into (\ref{eq:60}) yields:
\begin{equation}
D_{\text{KL}}(d_\pi \parallel d_{\tilde{\pi}}) \leq \sum_{k=0}^\infty \gamma \cdot \gamma^k \mathbb{E}_{s_k \sim \textrm{Pr}_\pi} \left[ D_{\text{KL}}(\pi(\cdot \mid s_k) \parallel \tilde{\pi}(\cdot \mid s_k)) \right]
\end{equation}
To match the definition of $d_\pi(s)$, we multiply and divide the right-hand side by $(1-\gamma)$:
\begin{equation}
D_{\text{KL}}(d_\pi \parallel d_{\tilde{\pi}}) \leq \frac{\gamma}{1-\gamma} \sum_{k=0}^\infty (1-\gamma)\gamma^k \mathbb{E}_{s_k \sim \textrm{Pr}_\pi} \left[ D_{\text{KL}}(\pi(\cdot \mid s_k) \parallel \tilde{\pi}(\cdot \mid s_k)) \right]
\end{equation}
Recognizing that $\sum_{k=0}^\infty (1-\gamma)\gamma^k \mathbb{E}_{s_k \sim \textrm{Pr}_\pi}[\cdot]$ is the expectation under the normalized discounted state-visitation distribution $s \sim d_\pi$, we reach the following inequality:
\begin{equation}
D_{\text{KL}}(d_\pi \parallel d_{\tilde{\pi}}) \leq \frac{\gamma}{1-\gamma} \mathbb{E}_{s \sim d_\pi} \left[ D_{\text{KL}}(\pi(\cdot \mid s) \parallel \tilde{\pi}(\cdot \mid s)) \right]
\label{eq:visitation-kl-d_pi}
\end{equation}
or equivalently,
\begin{equation}
D_{\text{KL}}(d_\pi \parallel d_{\tilde{\pi}}) \leq \gamma \mathbb{E}_{s \sim \rho_\pi} \left[ D_{\text{KL}}(\pi(\cdot \mid s) \parallel \tilde{\pi}(\cdot \mid s)) \right]
\label{eq:visitation-kl-rho_pi}
\end{equation}
Using (\ref{eq:visitation-kl-rho_pi}) in (\ref{eq:mid}) we get the desired upperbound in (\ref{eq:exact_mm_surrogate}).
\section{Comparison of MM and TRPO Surrogates} \label{mm_trpo}

The MM surrogate is:
\begin{align}
\label{1}
g^{\mathrm{MM}}_{\pi}(\widetilde{\pi})
={}&\eta(\pi)
+\sum_{s,a}\rho_\pi(s)\pi(a|s)
A_\pi(s,a)
\log\frac{\widetilde{\pi}(a|s)}{\pi(a|s)} \nonumber
\\
&+\frac{\epsilon_{\pi}}{1-\gamma}
\sum_s\rho_\pi(s)
D_{\mathrm{KL}}\big(
\pi(\cdot|s)\,\|\,\widetilde{\pi}(\cdot|s)
\big).
\end{align}

Subtracting (\ref{eq:trpo_surrogate}) from (\ref{1}), we obtain
\begin{align}
\label{3}
& g^{\mathrm{MM}}_{\pi}(\widetilde{\pi})
-g^{\mathrm{TRPO}}_{\pi}(\widetilde{\pi}) \nonumber
\\
={}&
\sum_{s,a}\rho_\pi(s)\pi(a|s)
A_\pi(s,a)
\big(\log r(s,a)-r(s,a)\big) 
\\
&+\frac{\epsilon_{\pi}(1-2\gamma)}{1-\gamma}
\sum_s\rho_\pi(s)
D_{\mathrm{KL}}\big(
\pi(\cdot|s)\,\|\,\widetilde{\pi}(\cdot|s)
\big). \nonumber
\end{align}

Using the identity in (\ref{eq:X}) equation (\ref{3}) can equivalently be written as

\begin{align}
\label{4}
&g^{\mathrm{MM}}_{\pi}(\widetilde{\pi})
-g^{\mathrm{TRPO}}_{\pi}(\widetilde{\pi}) \nonumber
\\
={}&
\sum_{s,a}\rho_\pi(s)\pi(a|s)
A_\pi(s,a)
\big(\log r(s,a)-r(s,a)+1\big)
\\
&+\frac{\epsilon_{\pi}(1-2\gamma)}{1-\gamma}
\sum_s\rho_\pi(s)
D_{\mathrm{KL}}\big(
\pi(\cdot|s)\,\|\,\widetilde{\pi}(\cdot|s)
\big). \nonumber
\end{align}

For \(r>0\), the following inequality holds:
\[
\log r-r+1\leq 0.
\]

Furthermore, since
\[
A_\pi(s,a)\geq - \epsilon_{\pi},
\]
we have
\begin{equation} \label{5}
    A_\pi(s,a)\big(\log r-r+1\big)
\leq
- \epsilon_{\pi} \big(\log r-r+1\big).
\end{equation}

Applying (\ref{5}) to the first term in (\ref{4}) gives
\begin{align}
\label{6}
&\sum_{s,a}\rho_\pi(s)\pi(a|s)
A_\pi(s,a)\big(\log r(s,a)-r(s,a)+1\big)
 \nonumber \\
&\quad\leq
 \epsilon_{\pi} \sum_{s,a}\rho_\pi(s)\pi(a|s)
\big(r(s,a)-1-\log r(s,a)\big).
\end{align}

Now, since
\[
\sum_a\pi(a|s)r(s,a)
=\sum_a\widetilde{\pi}(a|s)=1,
\]
we obtain

\begin{align}
\label{7}
&\sum_a\pi(a|s)
\big(r(s,a)-1-\log r(s,a)\big) \nonumber
\\
&\qquad=-\sum_a\pi(a|s)\log r(s,a)
\\
&\qquad=
D_{\mathrm{KL}}\big(
\pi(\cdot|s)\,\|\,\widetilde{\pi}(\cdot|s)
\big). \nonumber
\end{align}

Substituting (\ref{7}) into (\ref{6}), we arrive at

\begin{align}
\label{8}
&\sum_{s,a}\rho_\pi(s)\pi(a|s)
A_\pi(s,a)\big(\log r(s,a)-r(s,a)+1\big) \nonumber
\\
&\quad\leq
 \epsilon_{\pi} \sum_s\rho_\pi(s)
D_{\mathrm{KL}}\big(
\pi(\cdot|s)\,\|\,\widetilde{\pi}(\cdot|s)
\big).
\end{align}

Combining (\ref{4}) and (\ref{8}), we obtain the following upper bound:

\begin{align}
\label{10}
&g^{\mathrm{MM}}_{\pi}(\widetilde{\pi})
-g^{\mathrm{TRPO}}_{\pi}(\widetilde{\pi}) \nonumber
\\
&\quad\leq
\epsilon_{\pi}\frac{2-3\gamma}{1-\gamma}
\sum_s\rho_\pi(s)
D_{\mathrm{KL}}\big(
\pi(\cdot|s)\,\|\,\widetilde{\pi}(\cdot|s)
\big).
\end{align}

Since KL divergence is nonnegative, (\ref{10}) immediately implies that, whenever
\[
\gamma\geq\frac{2}{3},
\]
we have
\[
g^{\mathrm{MM}}_{\pi}(\widetilde{\pi})
\leq
g^{\mathrm{TRPO}}_{\pi}(\widetilde{\pi}).
\]

\section{Derivation of the MM Minimizer}
\label{app:exact-mm-minimize}
For a fixed state $s$, the criterion in (\ref{1}) is 
\begin{align}
\sum_a \pi (a \mid s) A_{\pi}(s,a)\log\frac{\widetilde{\pi} (a \mid s)}{\pi (a \mid s)}
+\frac{\epsilon_\pi}{1-\gamma}
D_{\rm KL}(\pi(a \mid s)\| \widetilde{\pi}(a \mid s))\nonumber\\
=\sum_a \pi (a \mid s)\left(A_{\pi}(s,a)-\frac{\epsilon_\pi}{1-\gamma}\right)
\log\frac{\widetilde{\pi} (a \mid s)}{\pi (a \mid s)},
\label{eq:exact_mm_state_objective}
\end{align}
Then the optimization problem to be solved is
\begin{equation}
\min_{\widetilde{\pi} (a \mid s)>0}\;\sum_a \pi (a \mid s)\left(A_{\pi}(s,a)-\frac{\epsilon_\pi}{1-\gamma}\right)
\log\frac{\widetilde{\pi} (a \mid s)}{\pi (a \mid s)}
\quad\text{subject to}\quad \sum_a \widetilde{\pi} (a \mid s)=1.
\label{eq:exact_mm_simplex_problem}
\end{equation}
For $\epsilon_\pi>0$ and $0<\gamma<1$, the coefficients
$A_{\pi}(s,a)-\epsilon_\pi/(1-\gamma)$ are strictly negative because
$A_{\pi}(s,a)\leq\epsilon_\pi$. Consequently, the objective in (\ref{eq:exact_mm_simplex_problem}) is strictly convex on the probability simplex \citep{boyd}, so a feasible stationary point is the unique global minimizer.
Introduce a Lagrange multiplier $\lambda_s$
for the normalization constraint and define
\begin{equation}
\mathcal{L}_s(\widetilde{\pi}(a \mid s),\lambda_s)
=\sum_a \pi (a \mid s)\left(A_{\pi}(s,a)-\frac{\epsilon_\pi}{1-\gamma}\right)
\log\frac{\widetilde{\pi} (a \mid s)}{\pi (a \mid s)}
+\lambda_s\left(\sum_a \widetilde{\pi} (a \mid s)-1\right).
\label{eq:exact_mm_lagrangian}
\end{equation}
Stationarity with respect to $\widetilde{\pi} (a \mid s)$ gives
\begin{equation}
\frac{\pi (a \mid s)\left(A_{\pi}(s,a)-\frac{\epsilon_\pi}{1-\gamma}\right)}{\widetilde{\pi} (a \mid s)}
+\lambda_s=0,
\end{equation}
so that
\begin{equation}
\widetilde{\pi} (a \mid s)=-\frac{\pi (a \mid s)}{\lambda_s}
\left(A_{\pi}(s,a)-\frac{\epsilon_\pi}{1-\gamma}\right).
\label{eq:exact_mm_q_lambda}
\end{equation}
Summing over actions and imposing $\sum_a \widetilde{\pi} (a \mid s)=1$ yields
\begin{align}
1&=-\frac{1}{\lambda_s}
\sum_a \pi (a \mid s)\left(A_{\pi}(s,a)-\frac{\epsilon_\pi}{1-\gamma}\right)\nonumber\\
&=-\frac{1}{\lambda_s}
\left(\underbrace{\sum_a \pi (a \mid s) A_{\pi}(s,a)}_{=0}
-\frac{\epsilon_\pi}{1-\gamma}\right),
\end{align}
which gives $\lambda_s=\epsilon_\pi/(1-\gamma)$. Substituting this
value into (\ref{eq:exact_mm_q_lambda}) gives
\begin{equation}
\widetilde{\pi} (a \mid s)=\pi (a \mid s)\left(1-\frac{1-\gamma}{\epsilon_\pi}A_{\pi}(s,a)\right).
\label{eq:exact_mm_lagrangian_solution}
\end{equation}
Returning to the policy notation, we obtain
\[
\widetilde\pi^{\rm MM}(a\mid s)
=\pi(a\mid s)\left(1-\frac{1-\gamma}{\epsilon_\pi}
A_\pi(s,a)\right),
\]
which is exactly (\ref{eq:exact_mm_update}).

\section{Proof of Monotonic Cost Descent}
\label{thm:miapo-monotonicity}
Given $\pi_k(a \mid s)$ and $A_{\pi_k}(s,a)$, one step update of MIAPO is given by: 
\begin{equation}
    \pi_{k+1}(a \mid s) = \pi_k (a \mid s) \left(1-\alpha \frac{A_{\pi_k}(s,a)}{\epsilon_{\pi_k}} \right) \quad \forall \; s
\end{equation}
Consequently,
\begin{align}
\eta(\pi_{k+1}) - \eta(\pi_k) &= 
\sum_s \rho_{\pi_{k+1}}(s)\left[\sum_{a}\pi_k(a\mid s)A_{\pi_k}(s,a)
-\frac{\alpha}{\epsilon_{\pi_k}}
\sum_a\pi_k(a\mid s)(A_{\pi_k}(s,a))^2 \right]\nonumber\\
&=-\frac{\alpha}{\epsilon_{\pi_k}}
\sum_{s,a}
\rho_{\pi_{k+1}}(s) \pi_{k}(a \mid s) (A_{\pi_k}(s,a))^2 \leq 0.
\label{eq:miapo_advantage_descent}
\end{align}

\section{Global optimality}
\subsection{Basic definition-based derivation}
\label{app:optimality-direct}

A policy $\pi^*$ for which
\begin{equation}
    A_{\pi^*}(s, a) \ge 0 \quad \forall \; (s,a) \label{eq:global_opt}
\end{equation}
is globally optimal. Indeed, using the performance difference formula, we see that
\begin{equation*}
    \eta(\pi) - \eta(\pi^*) = \mathbb{E}_{\pi}\left[\sum_{t=0}^{\infty} \gamma^t A_{\pi^*}(s_t, a_t)\right] \ge 0
\end{equation*}
for any other policy $\pi$. The sufficiency of (\ref{eq:global_opt}) is hence proved.

The condition in (\ref{eq:global_opt}) is also necessary. To show that, we have to use $V_\pi(s)$ in lieu of $\eta(\pi)$ because (\ref{eq:global_opt}) depends on the state $s$ whereas $\eta(\pi)$ does not. The question then arises if the same policy is optimal for both $\eta(\pi)$ and $V_\pi(s)$. To show that this is true, let $\pi^*$ be an optimal policy for $\eta(\pi)$ and let $\pi^{**}$ be optimal for $V_\pi(s)$. By definition, we have:
\begin{align*}
    \bar{\Delta} &= \eta(\pi^*) - \eta(\pi^{**}) = \mathbb{E}_{s_0}\big[V_{\pi^*}(s_0) - V_{\pi^{**}}(s_0)\big] \\
    &= \sum_{s_0} \rho(s_0)\big[V_{\pi^*}(s_0) - V_{\pi^{**}}(s_0)\big]
\end{align*}
Because $\pi^*$ is optimal for $\eta$, $\bar{\Delta} \le 0$. At the same time $\pi^{**}$ being optimal for $V_\pi(s)$ implies that $\bar{\Delta} \ge 0$. Hence $\bar{\Delta} = 0$, which immediately means that $\pi^{**}$ is also optimal for $\eta(\pi)$. The converse is also true, \ie $\pi^*$ is also optimal for $V_\pi(s)$, under the weak assumption of full initial support ($\rho(s_0) > 0\ \forall s_0$). Therefore, 
\begin{equation}
    V_{\pi^*}(s) = \min_{\pi} V_\pi(s) \label{eq:min_v}
\end{equation}

Now consider a policy that takes a single action $\bar{a}$ at state $s$ and then follows $\pi^*$. The expected discounted cost for this policy is $Q_{\pi^*}(s, \bar{a})$, and thus (see (\ref{eq:min_v})):
\begin{equation*}
    V_{\pi^*}(s) \le Q_{\pi^*}(s, \bar{a}) \quad \forall \bar{a}
\end{equation*}
which implies that
\begin{equation}
    \min_{\bar{a}} Q_{\pi^*}(s, \bar{a}) \ge V_{\pi^*}(s) \label{eq:min_q_ge_v}
\end{equation}

However, by definition, we have that:
\begin{align}
    V_{\pi^*}(s) &= \sum_{\bar{a}} \pi^*(\bar{a} \mid s) Q_{\pi^*}(s, \bar{a}) \ge \left[\sum_{\bar{a}} \pi^*({a} \mid s)\right] \min_{\bar{a}} Q_{\pi^*}(s, \bar{a}) \nonumber \\
    &= \min_{\bar{a}} Q_{\pi^*}(s, \bar{a}) \label{eq:v_ge_min_q}
\end{align}

From (\ref{eq:min_q_ge_v}) and (\ref{eq:v_ge_min_q}), it follows that:
\begin{equation*}
    V_{\pi^*}(s) = \min_{a} Q_{\pi^*}(s, a) \quad \forall \; (s,a)
\end{equation*}
Consequently,
\begin{equation*}
    A_{\pi^*}(s, a) = Q_{\pi^*}(s, a) - V_{\pi^*}(s) \ge 0 \quad \forall s, a
\end{equation*}
which proves the necessity of (\ref{eq:global_opt}).

The following consequence of (\ref{eq:global_opt}) maybe of interest  in the analysis of policy optimization methods. Because (\ref{eq:X}) holds for any optimal policy $\pi$ and because $A_{\pi^*}(s,a)\geq 0$ it follows that an optimal policy also satisfies 
\[
\pi^*(a\mid s)A_{\pi^*}(s,a)=0,\qquad \forall(s,a).
\]

\subsection{Lagrangian-based derivation}
\label{app:optimality-lagrangian}
The Lagrangian for the problem of minimizing $\eta(\tilde{\pi})$ over the probability simplex
\begin{equation*}
    \Delta = \left\{ \tilde{\pi}(a \mid s) \;\middle|\; \sum_{a} \tilde{\pi}(a \mid s) = 1 \text{ and } \tilde{\pi}(a \mid s) \ge 0 \;\forall  \; (s,a) \right\}
\end{equation*}
is given by:
\begin{equation}
    L(\tilde{\pi}, \nu, \lambda) = \sum_{s,a} \rho_{\tilde{\pi}}(s) \tilde{\pi}(a \mid s) A_\pi(s, a) + \sum_{s} \nu(s)\left[\sum_{a} \tilde{\pi}(a \mid s) - 1\right] - \sum_{s,a} \lambda(s, a) \tilde{\pi}(a \mid s) \label{eq:lagrangian}
\end{equation}
where the policy $\pi$ is arbitrary. The first term in (\ref{eq:lagrangian}) is an expression for the $\tilde{\pi}$-dependent part of $\eta(\tilde{\pi})$, and it holds only on $\Delta$. Therefore, for this term, as well as the other two terms in (\ref{eq:lagrangian}), we have to use a feasible directional derivative in lieu of a standard partial derivative. To do so, we consider the perturbed policy $\tilde{\pi}(a \mid s) = \pi(a \mid s) + \epsilon \omega(a \mid s)$ for sufficiently small $\epsilon > 0$ and
\begin{equation*}
    \sum_{a} \omega(a \mid s) = 0 \quad \forall s
\end{equation*}
(so that $\tilde{\pi}(a \mid s)$ remains in $\Delta$). A simple calculation then shows that:
\begin{align*}
    \eta(\pi + \epsilon \omega) - \eta(\pi) &= \sum_{s} \rho_{\pi + \epsilon \omega}(s) \sum_{a} \big[\pi(a \mid s) + \epsilon \omega(a \mid s)\big] A_\pi(s, a) \\
    &= \epsilon \sum_{s} \rho_{\pi + \epsilon \omega}(s) \sum_{a} \omega(a \mid s) A_\pi(s, a)
\end{align*}
(where we have used the fact that $\sum_{a} \pi(a \mid s) A_\pi(s, a) = 0$). 

Noting that $\rho_{\pi + \epsilon \omega}(s)$ is a continuous function in $\epsilon$, it follows from the above equation that the feasible directional derivative of $\eta(\tilde{\pi})$ is given by:
\begin{equation}
    \lim_{\epsilon \to 0} \frac{\eta(\pi + \epsilon \omega) - \eta(\pi)}{\epsilon} = \sum_{a,s} \rho_\pi(s) \omega(a \mid s) A_\pi(s, a) \label{eq:dir_deriv}
\end{equation}

From (\ref{eq:dir_deriv}) and (\ref{eq:lagrangian}), the KKT conditions for an optimal policy $\pi^*$ are as follows:

\paragraph{Stationarity:}
\begin{equation}
    \sum_{s,a} \big[\rho_{\pi^*}(s) A_{\pi^*}(s, a) + \nu^*(s) - \lambda^*(s, a)\big] \omega(a \mid s) = 0 \label{eq:stationarity}
\end{equation}
Consider two actions, $a_1$ and $a_2$, for which $\omega(a_1 \mid s) = 1$, $\omega(a_2 \mid s) = -1$, and $\omega(a \mid s) = 0$ elsewhere. For this choice of $\omega(a \mid s)$, we have from (\ref{eq:stationarity}) that:
\begin{equation*}
    \rho_{\pi^*}(s) A_{\pi^*}(s, a_1) + \nu^*(s) - \lambda^*(s, a_1) - \rho_{\pi^*}(s) A_{\pi^*}(s, a_2) - \nu^*(s) + \lambda^*(s, a_2) = 0 \quad \forall s
\end{equation*}
or equivalently,
\begin{equation*}
    \rho_{\pi^*}(s) A_{\pi^*}(s, a_1) - \lambda^*(s, a_1) = \rho_{\pi^*}(s) A_{\pi^*}(s, a_2) - \lambda^*(s, a_2) \quad \forall s
\end{equation*}
Because $a_1$ and $a_2$ are arbitrary, this means that
\begin{equation*}
    \rho_{\pi^*}(s) A_{\pi^*}(s, a) - \lambda^*(s, a) = \text{function of only } s.
\end{equation*}
Using this fact, we can satisfy (\ref{eq:stationarity}) by choosing $\nu^*(s)$ as below:
\begin{equation}
    \nu^*(s) = \lambda^*(s, a) - \rho_{\pi^*}(s) A_{\pi^*}(s, a) \label{eq:nu_star}
\end{equation}

\paragraph{Complementary slackness:}
\begin{equation}
    \lambda^*(s, a) \pi^*(a \mid s) = 0 \quad \forall a, s \label{eq:comp_slack}
\end{equation}
Multiplying both sides of (\ref{eq:nu_star}) by $\pi^*(a \mid s)$, summing over $a$, and using (\ref{eq:comp_slack}) and $\sum_{a} \pi^*(a \mid s) = 1$, we get:
\begin{equation*}
    \left(\sum_{a} \pi^*(a \mid s)\right) \nu^*(s) = \sum_{a} \underbrace{\pi^*(a \mid s) \lambda^*(s, a)}_{0} - \rho_{\pi^*}(s) \underbrace{\sum_{a} A_{\pi^*}(s, a) \pi^*(a \mid s)}_{0}
\end{equation*}
which means that
\begin{equation}
    \nu^*(s) = 0 \label{eq:nu_zero}
\end{equation}

\paragraph{Dual feasibility:}
\begin{equation}
    \lambda^*(s, a) \ge 0 \quad \forall \; (s, a) \label{eq:dual_feas}
\end{equation}
From (\ref{eq:nu_zero}) and (\ref{eq:nu_star}), we have that
\begin{equation*}
    \lambda^*(s, a) = \rho_{\pi^*}(s) A_{\pi^*}(s, a)
\end{equation*}
which, under the full support assumption $\rho_{\pi^*}(s) > 0\ \forall s$, implies that
\begin{equation}
    A_{\pi^*}(s, a) \ge 0 \quad \forall \; (s, a) \label{eq:kkt_adv}
\end{equation}
Also, observe that from (\ref{eq:comp_slack}) and (\ref{eq:kkt_adv}) we have:
\begin{equation*}
    \pi^*(a \mid s) A_{\pi^*}(s, a) = 0 \quad \forall \; (s, a)
\end{equation*}

Finally, note that the KKT conditions are only necessary for general non-convex problems. However, while the problem of minimizing $\eta(\tilde{\pi})$ is non-convex, the condition in (\ref{eq:kkt_adv}) is both necessary and sufficient for global optimality (a fact that follows directly from (\ref{eq:global_opt})).

\section{Global convergence theorem}
\label{app:global}
Consider a finite discounted MDP with discrete state space $\mathcal{S}$, discrete action space $\mathcal{A}$ and bounded per-step costs $c(s) \in [0, c_{\max}]$. 
Then $V_{\pi}(s)$ and $Q_{\pi}(s,a)$ lie in $[0, c_{\max}/(1-\gamma)]$ for every policy $\pi$. Consequently, $A_{\pi}(s,a) \in [-c_{\max}/(1-\gamma),\, c_{\max}/(1-\gamma)]$, which gives a uniform upper bound on $\epsilon_{\pi_k}$:
\[
    0 < \epsilon_{\pi_k}  \le \frac{c_{\max}}{1-\gamma} \triangleq M \quad \forall k \ge 0.
\]
Moreover, on the compact probability simplex, $V_{\pi}$, $Q_{\pi}$, and $A_{\pi}$ are continuous functions of $\pi$.

Taking the limit $k \to \infty$ in the update equation and using continuity of $A_{\pi}$ shows that any limit policy $\bar{\pi}(a \mid s)$ satisfies the following equation:
\[
    \bar{\pi}(a \mid s) = \bar{\pi}(a \mid s)\!\left(1 - \frac{A_{\bar{\pi}}(s,a)}{\bar{\epsilon}}\right)
    \implies
    \frac{\bar{\pi}(a \mid s) A_{\bar{\pi}}(s,a)}{\bar{\epsilon}} = 0,
\]
where $\bar{\epsilon} = \max_{(s,a)} |A_{\bar{\pi}}(s,a)| > 0$. Therefore $\bar{\pi}(a \mid s) A_{\bar{\pi}}(s,a) = 0$ for all $(s,a) \in \mathcal{S} \times \mathcal{A}$.

Next suppose for the sake of contradiction that there exists a state--action pair $(\bar{s}, \bar{a}) \in \mathcal{S} \times \mathcal{A}$ such that $A_{\bar{\pi}}(\bar{s}, \bar{a}) < 0$. By continuity of $A_{\pi}(\bar{s}, \bar{a})$ with respect to $\pi$ and convergence $\pi_k \to \bar{\pi}$, there exists an integer $K \ge 0$ such that for all $k \ge K$:
\[
    A_{\pi_k}(\bar{s}, \bar{a}) \le -\delta < 0 \quad \text{for some $\delta > 0$}.
\]
Using the uniform bound $\epsilon_{\pi_k} \le M$, the multiplicative update factor at $(\bar{s}, \bar{a})$ for every $k \ge K$ satisfies:
\[
    1 - \frac{A_{\pi_k}(\bar{s}, \bar{a})}{\epsilon_{\pi_k}} \ge 1 + \frac{\delta}{M} > 1.
\]
Applying this inequality recursively from iteration $K$ to $k > K$ yields:
\[
    \pi_k(\bar{s}, \bar{a})
    = \pi_K(\bar{s}, \bar{a}) \prod_{t=K}^{k-1} \left(1 - \frac{A_{\pi_t}(\bar{s}, \bar{a})}{\epsilon_{\pi_t}}\right)
    \ge \pi_K(\bar{s}, \bar{a}) \left(1 + \frac{\delta}{M}\right)^{k-K}.
\]
Because $1 + \delta/(M) > 1$, the right-hand side diverges to $+\infty$ as $k \to \infty$ (assuming that the pair $(\bar{s},\bar{a})$, was selected such that $\pi_k(\bar{s},\bar{a}) >0$) contradicting $\pi_k(\bar{s}, \bar{a}) \le 1$. Thus, no such pair $(\bar{s}, \bar{a})$ can exist, proving that $A_{\bar{\pi}}(s,a) \ge 0$ for all $(s,a) \in \mathcal{S} \times \mathcal{A}$. Theorem 2 then implies that $\bar{\pi}(a \mid s)$ is globally optimal.

\section{Experimental Setup and Hyperparameters}
This section describes the experimental configurations, implementation details, and hyperparameters used to evaluate MIAPO, PPO, and SPO in the selected benchmark environments. Unless otherwise specified, all three algorithms use identical environment configurations, network architectures, training budgets, and evaluation procedures to ensure a consistent comparison. The following subsections describe the experimental setup for each benchmark category, followed by the corresponding network architectures and algorithm-specific hyperparameters.

\subsection{Model-Based Finite MDP Benchmark Environment}
\label{subsec:model_based_mdp}

We construct synthetic finite MDPs with $\mathcal{S}$ states
and $\mathcal{A}$ actions to evaluate MIAPO against PPO and SPO. Transition
probabilities $P(\cdot \mid s,a)$ are constructed using an
exponential transition kernel, while state-action costs are
independently sampled as $c(s)\sim\mathcal{U}(0,1)$. The
rewards are defined as $r(s)=c_{\max}-c(s)$, where
$c_{\max}=\max_{s}c(s)$. Since $c_{\max}$ is constant, reward maximization is equivalent
to cost minimization. Accordingly, the advantages satisfy
$A^r_\pi(s,a)=-A^c_\pi(s,a)$. The initial state distribution and policy are uniform:
$\rho_0(s)=1/\mathcal{S}$ and
$\pi_0(a|s)=1/\mathcal{A}$. The known transition model allows exact policy evaluation.

All experiments use a
discount factor of $\gamma=0.95$, and a maximum of 150
optimization iterations. PPO and SPO
use a learning rate of $0.05$, four update epochs per
iteration, a clipping coefficient of $0.2$, a rollout
horizon of 32 steps, and an entropy regularization
coefficient of $0.01$.

\subsection{Classic RL Benchmark}
\label{app:app}
\subsubsection{Discrete Actions with Continuous State Observations}
\paragraph{CartPole-v1.}
CartPole consists of a cart balancing an attached pole, with a four-dimensional continuous observation space representing cart position and velocity, and pole angle and angular velocity. It has two discrete actions corresponding to applying force in either direction and is used to evaluate policy learning on a relatively simple control task.

\paragraph{LunarLander-v3.}
LunarLander simulates a spacecraft attempting to land safely on a designated landing pad. Its observation space consists of eight continuous variables describing position, velocity, orientation, angular velocity, and leg-contact indicators, with four discrete actions controlling the main and side engines. It provides a more challenging benchmark involving coordinated control and landing stability.

\paragraph{Acrobot-v1.}
Acrobot models a two-link underactuated robotic system in which the objective is to swing the lower link above a specified height. It has six continuous observations describing joint angles and angular velocities, and three discrete actions corresponding to applied joint torques. It tests policy optimization in nonlinear dynamics with delayed and coordinated control.
\\
\\
During training, the agents collect trajectories, estimate advantages, and update their policies using the respective optimization methods. The experiments are conducted for three independent random seeds, with the resulting learning curves presented in Figure~\ref{fig:discrete_results}.

\subsubsection{Continuous Actions with Continuous State Observations}

\paragraph{Reacher-v4.}
Reacher simulates a two-jointed robotic arm tasked with moving its end effector towards a randomly positioned target. It has an 11-dimensional continuous observation space and a two-dimensional continuous action space controlling the joint torques. It evaluates policy optimization in precise robotic manipulation tasks involving continuous control and target-reaching objectives.

\paragraph{Hopper-v4.}
Hopper models a one-legged robot learning to hop forward while maintaining balance. It has an 11-dimensional continuous observation space and a three-dimensional continuous action space representing joint torques. It evaluates policy optimization for dynamic locomotion with relatively few control variables.

\paragraph{Walker2d-v4.}
Walker2d represents a two-dimensional bipedal robot that must coordinate its legs to walk forward. Its observation space is 17-dimensional, while its six-dimensional continuous action space controls the joint torques. It tests coordinated multi-joint control and locomotion stability.

\paragraph{HalfCheetah-v4.}
HalfCheetah simulates a two-dimensional cheetah-like robot tasked with running forward. It has a 17-dimensional continuous observation space and six continuous control actions corresponding to joint torques. It provides a benchmark for learning efficient locomotion under continuous control.

\paragraph{Ant-v4.}
Ant models a four-legged robot that must move forward while maintaining stability. It has a 27-dimensional continuous observation space and an eight-dimensional continuous action space controlling its joints. It introduces higher-dimensional state and action spaces, testing the scalability of policy optimization methods.

\paragraph{InvertedDoublePendulum-v4.}
InvertedDoublePendulum considers a cart balancing a two-link pendulum in an upright position. It has an 11-dimensional continuous observation space and a single continuous action representing the applied cart force. It evaluates policy optimization under nonlinear and highly sensitive stabilization dynamics.

\paragraph{InvertedPendulum-v4.}
InvertedPendulum involves balancing an inverted pole mounted on a moving cart. Its observation space is four-dimensional, and its single continuous action controls the applied cart force. It provides a relatively simple continuous-control benchmark focused on stabilization.

\paragraph{Swimmer-v4.}
Swimmer simulates a multi-link aquatic robot that learns to move forward by coordinating the movement of its body segments. It has an eight-dimensional continuous observation space and a two-dimensional continuous action space controlling its joints. It evaluates policy optimization in locomotion tasks involving coordinated movements and continuous control.

\paragraph{Humanoid-v4.}
Humanoid models a full-body humanoid robot tasked with maintaining balance and moving forward. It has a 376-dimensional continuous observation space and a 17-dimensional continuous action space controlling its joints. It provides a challenging benchmark involving high-dimensional observations, multiple degrees of freedom, and complex locomotion dynamics.
\\
\\
For each environment, the agents collect trajectories, estimate advantages, and update their policies using the respective optimization methods. The experiments are conducted across five independent random seeds, and the resulting training performance is reported in Figure~\ref{fig:continuous_results}.

\subsection{Atari Experiments}
The Atari benchmark is used to evaluate reinforcement learning algorithms on visually rich environments involving high-dimensional image observations and discrete action spaces. Unlike classic control and MuJoCo tasks, agents must learn useful representations directly from pixel observations while simultaneously learning effective control policies. This makes Atari a challenging benchmark for assessing the ability of policy optimization methods to handle high-dimensional inputs and complex decision-making tasks. We evaluate MIAPO, PPO, and SPO for $16$ Atari environments using convolutional neural network (CNN) policies. The agents interact with each environment, collect trajectories, estimate advantages, and update their policies using the respective optimization methods. Training performance is evaluated across three independent random seeds, with the resulting learning curves presented in Figure~\ref{fig:atari_results}. The source code and experimental implementation are available at: \url{https://github.com/Gurucharan0/miapo}.

\subsection{Network Architecture and Hyperparameters}
\label{app:hyper}

The hyperparameter configurations used in the experiments are summarized in Table~\ref{tab:hyperparameters}, while the neural network architectures are detailed in Table~\ref{tab:neural_network_parameters}. For each benchmark environment, MIAPO, PPO, and SPO use the same training configuration, including the learning rate, rollout horizon, batch size, number of update epochs, and other optimization parameters, wherever applicable. This ensures that the comparison between the three methods is conducted under consistent experimental settings. The configurations differ across benchmark categories to accommodate the characteristics of their respective environments. Algorithm-specific differences are restricted to the corresponding policy optimization procedures.

\begin{table}[t]
\centering
\small
\renewcommand{\arraystretch}{1.15}
\setlength{\tabcolsep}{3pt}

\begin{tabularx}{\linewidth}{@{}lXXX@{}}
\toprule
\textbf{Hyperparameter}
& \textbf{Discrete Actions (Gym)}
& \textbf{Continuous Actions (MuJoCo)}
& \textbf{Atari} \\
\midrule
Number of parallel environments & 4 & 8 & 8 \\
Horizon ($T$) & 128 & 256 & 128 \\
Learning rate & $2.5\times10^{-4}$ & $3\times10^{-4}$ & $2.5\times10^{-4}$ \\
Total steps & 500K & 10M & 10M \\
Optimizer & Adam & Adam & Adam \\
Batch size & 512 & 512 & 1,024 \\
Update epochs & 4 & 10 & 4 \\
Mini-batches & 4 & 4 & 4 \\
Mini-batch size & 128 & 512 & 256 \\
GAE parameter ($\lambda$) & 0.95 & 0.95 & 0.95 \\
Discount factor ($\gamma$) & 0.99 & 0.99 & 0.99 \\
Value loss coefficient ($c_1$) & 0.5 & 0.5 & 0.5 \\
Entropy coefficient ($c_2$) & 0.01 & 0.0 & 0.01 \\
Probability ratio hyperparameter ($\epsilon$) & 0.2 & -- & 0.2 \\
\bottomrule
\end{tabularx}

\caption{Default hyperparameter configurations for the discrete-action,
continuous-action, and Atari experiments.}
\label{tab:hyperparameters}
\end{table}

\begin{table}[t]
\centering
\small
\renewcommand{\arraystretch}{1.15}
\setlength{\tabcolsep}{3pt}

\begin{tabularx}{\linewidth}{@{}l l X@{}}
\toprule
\textbf{Experiment} & \textbf{Neural Network} & \textbf{Configuration} \\
\midrule

\multirow{7}{*}{MuJoCo and Gym}
& Network architecture & Fully connected MLP \\
& Number of hidden layers & 2 \\
& Neurons per hidden layer & 64, 64 \\
& Activation function & Tanh \\
& Actor output layer & $|\mathcal{A}|$ neurons (Linear) \\
& Critic output layer & 1 neuron (Linear) \\
& Policy distribution &
$\mathcal{N}\bigl(\mu_\theta(s),
\operatorname{diag}(\sigma_\theta^2(s))\bigr)$ \\

\midrule

\multirow{9}{*}{Atari}
& Network architecture &
CNN with shared encoder and separate actor--critic heads \\
& Convolutional filters & 32, 64, 64 \\
& Kernel sizes & $8\times8$, $4\times4$, $3\times3$ \\
& Strides & 4, 2, 1 \\
& Fully connected layer & 512 neurons \\
& Activation function & ReLU \\
& Actor output layer & $|\mathcal{A}|$ neurons (Linear) \\
& Critic output layer & 1 neuron (Linear) \\
& Policy distribution &
$\operatorname{Categorical}(\pi_\theta(\cdot\mid s))$ \\

\bottomrule
\end{tabularx}

\caption{Neural network architectures and configurations used
in the Gym, MuJoCo, and Atari experiments.}
\label{tab:neural_network_parameters}
\end{table}

\bibliography{main}

\end{document}